\documentclass[letterpaper]{article} 
\usepackage{aaai2027}  
\usepackage[hyphens]{url}  
\usepackage{graphicx} 
\usepackage{natbib}  
\usepackage{caption} 
\usepackage{algorithm}
\usepackage{algorithmic}
\usepackage{amssymb}
\usepackage{amsmath}
\usepackage{multirow}
\usepackage{newfloat}
\usepackage{listings}
\DeclareCaptionStyle{ruled}{labelfont=normalfont,labelsep=colon,strut=off} 
\floatstyle{ruled}
\newfloat{listing}{tb}{lst}{}
\floatname{listing}{Listing}

\usepackage{booktabs}

\usepackage{tabularx}
\usepackage{array}
\usepackage{makecell}

\newcolumntype{M}[1]{>{\centering\arraybackslash}m{#1}}

\newcommand{\casepanel}[1]{%
    \raisebox{-0.5\height}{%
        \includegraphics[
            width=0.275\textwidth
        ]{#1}%
    }%
}

\newcommand{\datasetname}[1]{%
    \rotatebox[origin=c]{90}{\textbf{#1}}%
}

\newcommand{\sensitivitypanel}[2]{%
\begin{minipage}[t]{0.465\textwidth}
    \centering
    \includegraphics[
        width=\linewidth
    ]{#1}
    \par\smallskip
    \small #2
\end{minipage}%
}

\title{CoRE: Learning to Retrieve Context-Compatible Normal References for Multivariate Time Series Anomaly Detection}
\author{
    Weixu Wang\textsuperscript{\rm 1},
    Xiaobo Zhou\textsuperscript{\rm 1}\corresponding,
    Xin Qiao\textsuperscript{\rm 1},
    Tie Qiu\textsuperscript{\rm 1},
    Yuto Lim\textsuperscript{\rm 2}
}
\affiliations{
    \textsuperscript{\rm 1}School of Computer Science and Technology, Tianjin University, Tianjin 300354, China\\
    \textsuperscript{\rm 2}School of Information Science, Japan Advanced Institute of Science and Technology, Nomi City 923-1292, Japan\\
    \{weixuwang, xiaobo.zhou, xinqiao\}@tju.edu.cn,
    qiutie@ieee.org, ylim@jaist.ac.jp
}

\begin{document}

\maketitle

\begin{abstract}
Recent representation-based methods have advanced multivariate time series anomaly detection (MTSAD) by measuring deviations between test samples and normal references in latent space. However, prevailing approaches typically pool references across all operating contexts and perform global matching. Consequently, a context-incompatible response may still match normal references from another context, making context-dependent anomalies difficult to detect. To overcome this limitation, we propose CoRE, a novel Context-Compatibility-guided Reference Retrieval framework that evaluates each response only against normal references compatible with its preceding context. To ensure reliable retrieval in dynamically evolving systems, CoRE employs evolution-refined compatibility learning, which first establishes stable state-level regions and then refines them with evolution cues to distinguish similar states following different trends. CoRE further combines reference deviation with context-response incompatibility for anomaly scoring, thereby mitigating misleading cross-context matches and making context-dependent anomalies more distinguishable. Extensive experiments on five real-world datasets demonstrate that CoRE achieves state-of-the-art (SOTA) performance.
\end{abstract}

\section{Introduction}
\label{sec1_introduction}

Modern cyber-physical systems (CPSs), including industrial processes~\cite{wen2022robust}, spacecraft~\cite{hundman2018MSL_SMAP}, and smart grids~\cite{barua2020smart_grid}, continuously generate multivariate time series that characterize their operating states and temporal evolution. By identifying potential anomalies within these series, multivariate time series anomaly detection can promptly prevent underlying risks from escalating, thereby safeguarding the secure and stable operation of CPSs~\cite{Darban2024deep,schmidl2022anomaly}.

\begin{figure}[t]
    \centering
    \includegraphics[width=0.46\textwidth, height=0.22\textheight]{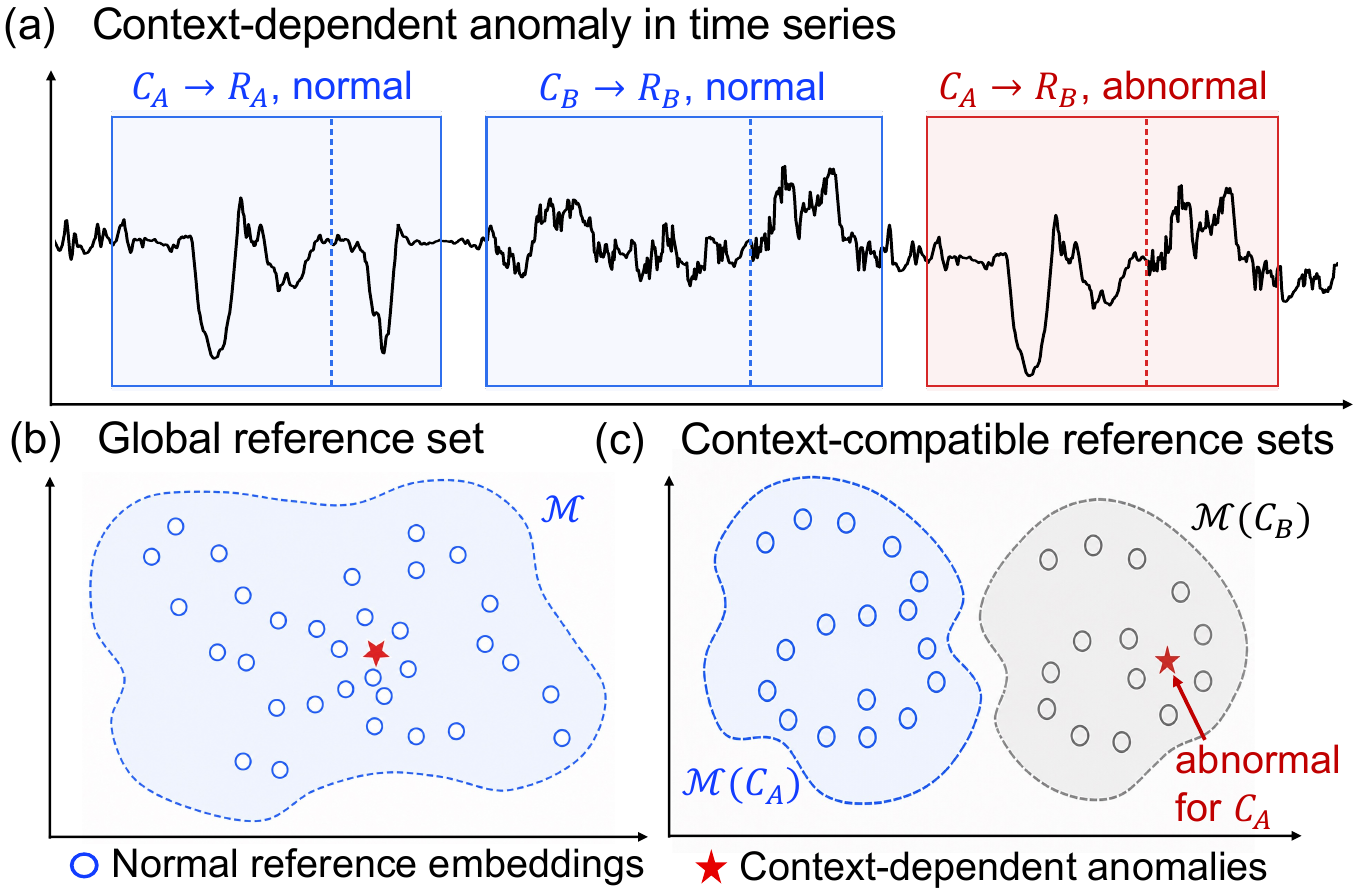}
    \caption{
Motivation for context-compatible reference retrieval.
(a) An example of context-dependent anomalies, where response $R_B$ is normal under context $C_B$ but abnormal under $C_A$.
(b) Global reference matching fails to detect context-dependent anomalies (red star).
(c) Context-compatible reference retrieval excludes misleading cross-context matches, making these anomalies distinguishable.
}
    \label{fig1:motivation}
\end{figure}

Early MTSAD methods primarily relied on reconstruction errors, assuming that anomalies are inherently harder to reconstruct than normal patterns~\cite{liu2024elephant}. However, this assumption does not always hold in practice. Powerful deep learning models often suffer from overgeneralization, allowing them to accurately reconstruct even abnormal inputs, thereby diminishing the discriminative gap between normal and abnormal instances~\cite{shentu2025dada}. Consequently, recent studies have increasingly shifted toward representation-based detection~\cite{song2023memto}. Instead of reconstructing raw inputs, prevailing approaches map normal samples into a latent space and represent them using a memory bank or a set of learned prototypes~\cite{park2026paano,shen2025h-pad}. During inference, anomalies are identified by measuring the latent deviation of test samples from their nearest normal references.

Despite their effectiveness, these methods commonly rely on a \textbf{global reference matching} paradigm, where normal references collected under different operating contexts are pooled into a single set. This paradigm implicitly regards a response as normal whenever it resembles any globally normal reference. However, in complex CPSs, the normality of a response is inherently context-dependent~\cite{carmona2021ncad}. For example, high CPU usage may be normal under a heavy workload but anomalous when the system is idle. Therefore, whether a response is abnormal depends not only on its own pattern but also on its compatibility with the preceding context. As illustrated in Fig.~\ref{fig1:motivation}(a), $R_A$ and $R_B$ are normal responses under contexts $C_A$ and $C_B$, respectively, whereas $C_A \!\rightarrow\! R_B$ is anomalous because $R_B$ is incompatible with $C_A$. We refer to such globally normal yet context-incompatible responses as \textbf{context-dependent anomalies}. Nevertheless, as shown in Fig.~\ref{fig1:motivation}(b), since the global reference set contains normal responses from all contexts, $R_B$ may still closely match references associated with $C_B$, even when it follows $C_A$. Such misleading cross-context matching obscures its incompatibility with $C_A$, making $R_B$ difficult to distinguish from normal responses.

This limitation motivates us to develop a compatibility-guided reference retrieval mechanism that restricts anomaly evaluation to context-compatible normal references. As depicted in Fig.~\ref{fig1:motivation}(c), $C_A$ and $C_B$ correspond to two compatible reference sets $\mathcal{M}(C_A)$ and $\mathcal{M}(C_B)$, respectively. When $R_B$ follows $C_A$, it is compared exclusively against references in $\mathcal{M}(C_A)$, while those associated with $C_B$ are excluded from the admissible matching scope. Consequently, $R_B$ can no longer exploit normal references from an incompatible context. This retrieval mechanism prevents misleading cross-context matches and makes the incompatibility of $C_A\!\rightarrow\!R_B$ more distinguishable.

\begin{figure}[t]
    \centering
    \includegraphics[width=0.4\textwidth]{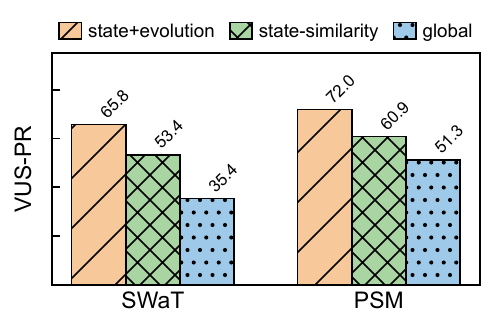}
    \caption{Impact of contextual state and evolution cues on reference retrieval.}
    \label{fig2:motivation}
\end{figure}

However, reliably retrieving context-compatible references is non-trivial. A straightforward approach is to model contextual states and select references with similar states. Yet in dynamically evolving CPSs, similar states may exhibit different evolution trends and consequently correspond to distinct responses (e.g., identical liquid levels in a tank may correspond to either a continuous filling or an emptying process). As shown in Fig.~\ref{fig2:motivation}, although the similarity-based retrieval method improves upon global matching, it may still retain references with incompatible evolution trends. Therefore, reliable reference retrieval requires jointly considering contextual states and their evolution. Directly learning from both cues, however, can be unstable since highly variable evolution patterns may disrupt the underlying state structure, making stable context-response compatibility difficult to establish.

In this work, we propose \textbf{CoRE}, a novel \textbf{Co}ntext-Compatibility-guided \textbf{R}eference r\textbf{E}trieval framework for MTSAD. Instead of relying on global matching, CoRE learns the compatibility between each response and its preceding context, restricting anomaly evaluation to compatible normal references. Beyond the encoding module, CoRE comprises two core components. First, we develop an \textbf{Evolution-Refined Compatibility Learning} module. To prevent highly dynamic evolution cues from destabilizing the underlying compatibility structure, we first establish stable state-level compatibility regions and then refine them with evolution cues, distinguishing responses associated with similar states but different evolution trends. Second, a \textbf{Retrieval-based Anomaly Criterion} is designed to retrieve context-compatible normal references from the learned compatibility space. It scores each test response by jointly measuring its deviation from these references and its incompatibility with the preceding context. In this way, CoRE filters out context-incompatible references that would otherwise cause misleading cross-context matches, making context-dependent anomalies more distinguishable. The main contributions are summarized as follows:

\begin{itemize}

\item We identify the global reference matching bottleneck in representation-based MTSAD and propose CoRE, which retrieves context-compatible normal references for detecting context-dependent anomalies.

\item We introduce an evolution-refined compatibility learning strategy that progressively refines stable state-level regions with evolution cues, distinguishing contexts with similar states but different evolution trends.

\item We formulate a retrieval-based anomaly criterion that combines deviation from compatible references with context-response incompatibility to better distinguish context-dependent anomalies.

\item Extensive experiments on five real-world MTSAD benchmarks demonstrate that CoRE achieves SOTA performance.

\end{itemize}

\begin{figure*}[ht]
    \centering
    \includegraphics[width=0.95\textwidth]{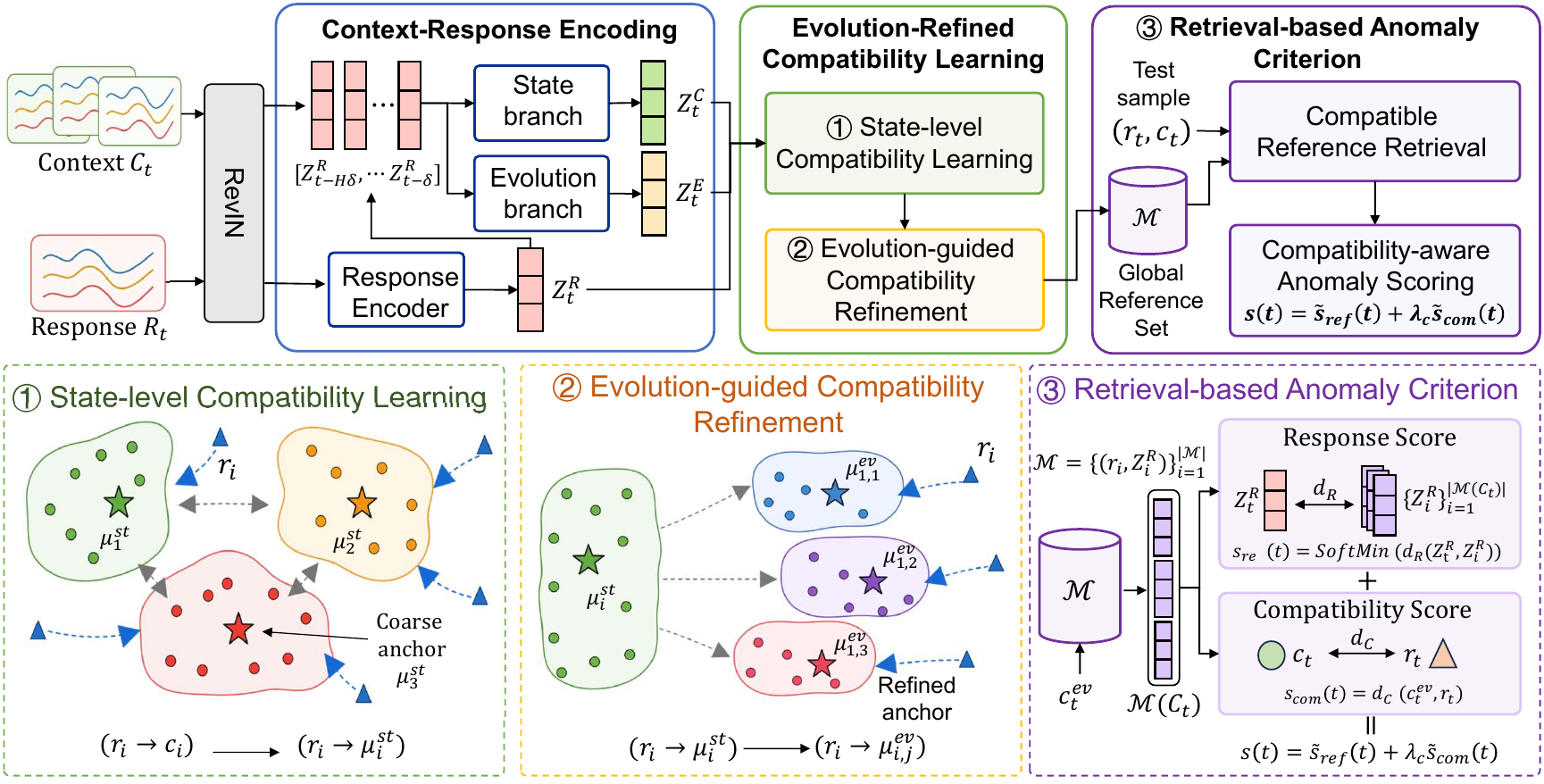}
    \caption{The overall architecture of the CoRE framework.}
    \label{fig:architecture}
\end{figure*}

\section{Related Work}
\label{sec2_related_work}

\subsection{Reconstruction-based Anomaly Detection}
Reconstruction-based methods employ advanced architectures (e.g., Transformers~\cite{liu2024itransformer, tuli2022tranad}, MLPs~\cite{wang2025timemixer++, tang2024mlp}) to learn normal temporal patterns and identify anomalies through reconstruction errors. To improve discriminability, recent works explicitly model structural associations that anomalies tend to disrupt. For example, Anomaly Transformer~\cite{Wu2022AnomalyTrans} and DCdetector~\cite{Yang2023DCdetector} exploit temporal association discrepancies to highlight isolated anomalous points. CATCH~\cite{wu2025catch} models fine-grained frequency patterns to detect heterogeneous subsequence anomalies. Furthermore, CrossAD~\cite{li2025crossad} employs cross-scale reconstruction to reveal structural disruptions across multiple granularities. Despite these structural enhancements, the core detection criteria of these methods remain intrinsically tied to reconstruction errors. Consequently, their performance often degrades when highly expressive models over-generalize and inadvertently reconstruct abnormal inputs well.

\subsection{Representation-based Anomaly Detection}
Rather than recovering input observations, representation-based methods encode time series into discriminative embedding spaces, scoring anomalies via their geometric distance from established normal boundaries. Recent studies employ diverse strategies to refine the representation space. One branch focuses on contrastive and structural learning; for example, CAROTS~\cite{kim2025causality} leverages causality-aware contrastive learning to separate normal variations from causal disruptions, and ScatterAD~\cite{yin2026scatterad} captures complementary temporal-topological structures through cross-view learning. Another branch optimizes memory banks or prototypes to anchor normal behaviors. For instance, MEMTO~\cite{song2023memto} and PaAno~\cite{park2026paano} utilize a memory bank of normal prototypes to represent typical temporal behaviors, scoring anomalies based on their feature distances to these memorized references. Similarly, recent prototype-guided models like H-PAD~\cite{shen2025h-pad} and GBOC~\cite{shen2026GBOC} explicitly construct a global dictionary of normal prototypes, identifying anomalies by quantifying the latent discrepancies between test embeddings and their nearest normal references. While these techniques significantly enhance representation discriminability, they mainly rely on a global matching paradigm. Specifically, test samples are typically matched against globally pooled normal memories or prototypes, overlooking whether the retrieved references are compatible with their preceding context.

\section{Methodology}
\label{sec3_methodology}

\subsection{Problem Formulation}
\label{sec3_1_problem}

Given a multivariate time series \(\mathcal{X}=\{x_t\}_{t = 1}^{T}\), where \(x_t\in \mathbb{R}^N\) denotes the observations of \(N\) variables at timestep \(t\), MTSAD learns an anomaly scoring function from normal training data. We first divide \(\mathcal{X}\) into unit-stride sliding windows \(\mathcal{W}=\{W_t\}_{t=L}^{T}\), where \(W_t=[x_{t-L+1}, \cdots, x_t] \in \mathbb{R}^{N \times L}\). Each detection unit is formulated as a context-response pair:
\begin{equation}
R_t=W_t,\quad
C_t=[W_{t-H\delta},W_{t-(H-1)\delta},\ldots,W_{t-\delta}],
\label{eq:context_response_pair}
\end{equation}
where $L$ is the window length, $H$ is the number of historical windows, and $\delta$ denotes the sampling stride between adjacent historical windows.

Conventional reference-based detectors compare the response representation $Z_t^R=f_R(R_t)$ against a global normal reference set $\mathcal{M}$. However, since the normality of a response inherently depends on its preceding context, using the entire $\mathcal{M}$ may lead to misleading matches from incompatible contexts. 

To address this limitation, CoRE retrieves a context-compatible subset $\mathcal{M}(C_t)\subseteq\mathcal{M}$ and defines the reference deviation-based anomaly score as
\begin{equation}
s_{ref}(t)
=d\bigl(Z_t^R,\mathcal{M}(C_t)\bigr),
\end{equation}
where $d(\cdot,\cdot)$ measures the deviation from the retrieved reference set. This retrieval mechanism excludes misleading references from incompatible contexts.

\subsection{Overall Architecture}
\label{sec:overall}

As illustrated in Fig.~\ref{fig:architecture}, CoRE replaces global matching with context-compatible retrieval through three modules: Context-Response Encoding, Evolution-Refined Compatibility Learning, and the Retrieval-based Anomaly Criterion. Specifically, the encoding module extracts response, contextual-state, and evolution representations. The compatibility learning module organizes the shared compatibility space in a coarse-to-fine manner, first establishing state-level regions and then refining the context structure and response associations within each region using evolution cues. After training, representative normal responses constitute a compact reference set. During inference, the Retrieval-based Anomaly Criterion queries this set with the evolution-aware context embedding and combines deviation from the retrieved references with context-response incompatibility to produce the final anomaly score. This conditioned scoring remains sensitive to both response-level deviations and globally normal yet context-incompatible responses.

\subsection{Context-Response Encoding}
\label{sec3_2_encoding}

Learning context-response compatibility requires representations that characterize not only the observed response but also the operating state and evolution of its preceding context. Given a context-response pair $(C_t,R_t)$, we normalize all windows using RevIN~\cite{kim2021revin} and process them with a shared response encoder. This produces the current response representation $Z_t^R$ and historical representations, from which the contextual state $Z_t^C$ and evolution $Z_t^E$ are derived.

\subsubsection{Response Encoding.}
Given a normalized response window $R_t\in\mathbb{R}^{N\times L}$, we decompose it into $N$ univariate sequences $\{R_{t,i}\}_{i=1}^{N}$. A shared lightweight dilated TCN~\cite{bai2018TCN} with temporal global average pooling is applied to extract variable-wise features. Next, we learn an adaptive dependency matrix $A\in\mathbb{R}^{N\times N}$ following Graph WaveNet~\cite{wu2019graph} and aggregate cross-variable information via gated residual message passing. Stacking the resulting representations yields $Z_t^R=[z_{t,1}^R,\ldots,z_{t,N}^R]^\top \in\mathbb{R}^{N\times d_R}$. 

\subsubsection{Context Encoding.} 
For the historical windows in $C_t$, we reuse the response encoder to obtain their representations $\mathcal Z_t^R=[Z_{t-H\delta}^R,\ldots,Z_{t-\delta}^R] \in\mathbb{R}^{H\times N\times d_R}$. A shared GRU is then applied along the historical-window dimension for each variable, and its final hidden state is projected to obtain
\begin{equation}
\begin{gathered}
z_{t,i}^C = \phi_C\left( \operatorname{GRU} (z_{t-H\delta,i}^R,\ldots,z_{t-\delta,i}^R) \right),\\
Z_t^C = [z_{t,1}^C,\ldots,z_{t,N}^C]^\top \in\mathbb{R}^{N\times d_C}.
\end{gathered}
\label{eq:context_state_encoding}
\end{equation}

To complement this state-level summary, we explicitly characterize the context evolution using the overall and recent changes of its historical representations:
\begin{equation}
\begin{aligned}
\Delta_t^{\mathrm{overall}} &= \operatorname{Norm}_{\mathrm{row}} \left( Z_{t-\delta}^R-Z_{t-H\delta}^R \right),\\
\Delta_t^{\mathrm{recent}} &= \operatorname{Norm}_{\mathrm{row}} \left( Z_{t-\delta}^R-Z_{t-2\delta}^R \right),\\
Z_t^E =& \phi_E \left( \Delta_t^{\mathrm{overall}} \Vert \Delta_t^{\mathrm{recent}} \right) \in\mathbb{R}^{N\times d_E},
\end{aligned}
\label{eq:context_evolution_encoding}
\end{equation}
where $\operatorname{Norm}_{\mathrm{row}}$ denotes row-wise $\ell_2$ normalization. The overall change captures cumulative evolution throughout the context, whereas the recent change emphasizes its latest direction. Accordingly, $Z_t^C$ provides a state-level context summary, while $Z_t^E$ supplies evolution cues for subsequent compatibility refinement.

\subsubsection{Encoder Pretraining.} 
Before compatibility learning, we sequentially pretrain the response encoder and the context-state encoder on normal context-response pairs. We first attach an auxiliary decoder $\omega_R$ to reconstruct the response window from $Z_t^R$. After fixing the pretrained response encoder, an auxiliary predictor $\omega_C$ is used to estimate the representation of the paired subsequent response from $Z_t^C$:
\begin{equation}
\begin{aligned}
\widehat R_t &= \omega_R(Z_t^R), & \mathcal L_{\mathrm{rec}} &= \frac{1}{NL} \left\| R_t-\widehat R_t \right\|_F^2,\\
\widehat Z_t^R &= \omega_C(Z_t^C), & \mathcal L_{\mathrm{pred}} &= \frac{1}{Nd_R} \left\| \widehat Z_t^R-\operatorname{sg}(Z_t^R) \right\|_F^2,
\end{aligned}
\end{equation}
where $\operatorname{sg}(\cdot)$ denotes the stop-gradient operation. The two objectives preserve response patterns and response-relevant context information, respectively. Both auxiliary heads are discarded after pretraining.

\subsection{Evolution-Refined Compatibility Learning}
\label{sec3_3_compatibility}
To support context-conditioned retrieval, we organize normal contexts and responses in a shared compatibility space. Since similar contextual states can yield multiple normal responses, directly aligning each response with its paired context point may fragment the space. Therefore, we adopt a coarse-to-fine strategy. The first stage establishes coarse state-consistent regions and associates normal responses with these regions. The second stage activates evolution information to differentiate contexts and refine response associations within each region. 

Given the encoded representations, we first aggregate their variable-wise features and map them into a shared $d$-dimensional space:
\begin{equation}
\begin{aligned}
\bar z_t^Q =& \operatorname{Pool}(Z_t^Q), \quad Q\in\{C,E,R\},\\
r_t = \operatorname{Norm}& \left( \psi_R(\bar z_t^R) \right),  \quad c_t^{\mathrm{st}} = \operatorname{Norm} \left( \psi_C(\bar z_t^C) \right), \\
c_t^{\mathrm{ev}} &= \operatorname{Norm} \left( \psi_C(\bar z_t^C) + \psi_E(\bar z_t^E) \right), 
\end{aligned}
\label{eq:compatibility_mapping}
\end{equation}
where $\operatorname{Pool}(\cdot)$ aggregates along the variable dimension, $\psi_C$, $\psi_E$, and $\psi_R$ are separate learnable projection heads, and $\operatorname{Norm}(\cdot)$ denotes $\ell_2$ normalization. During the learning process, the state-level stage uses the state-only embedding $c_t^{\mathrm{st}}$, whereas the refinement stage activates the evolution branch and uses $c_t^{\mathrm{ev}}$. The response embedding $r_t$ is shared by both stages. Since these embeddings lie on the unit hypersphere, we use cosine distance $d(u,v)=1-u^\top v$ throughout the compatibility learning.

\subsubsection{State-Level Compatibility Learning.}

This stage first organizes the state-only context embeddings into coarse local regions and then associates normal responses with these regions. For each sample $i$ in a mini-batch $\mathcal B$, we derive a normalized state descriptor $s_i=\operatorname{Norm}(\bar z_i^C)$ from the pretrained contextual state representation. Excluding $i$ itself, the $K_s^+$ nearest and $K_s^-$ farthest descriptors form the state-similar set $\mathcal P_i^{\mathrm{st}}$ and state-dissimilar set $\mathcal N_i^{\mathrm{st}}$, respectively.

Specifically, we organize the state-only context embeddings with a margin-based objective:
\begin{equation}
\begin{aligned}
\mathcal L_{\mathrm{str}}^{\mathrm{st}} = \frac{1}{|\mathcal B|} \sum_{i\in\mathcal B}
\Bigg[ & \frac{1}{|\mathcal P_i^{\mathrm{st}}|} \sum_{j\in\mathcal P_i^{\mathrm{st}}}
\left[ d(c_i^{\mathrm{st}},c_j^{\mathrm{st}}) - m_s^+ \right]_+^2
\\
+ 
& \frac{\lambda_s}{|\mathcal N_i^{\mathrm{st}}|} \sum_{j\in\mathcal N_i^{\mathrm{st}}} 
\left[ m_s^- - d(c_i^{\mathrm{st}},c_j^{\mathrm{st}}) \right]_+^2
\Bigg]
+
\lambda_v\mathcal L_{\mathrm{var}},
\end{aligned}
\label{eq:state_structuring}
\end{equation}
where $m_s^+ < m_s^-$ are the positive and negative margins. The positive term stops attracting state-similar contexts once they enter a local radius, while the negative term separates contexts with distinct states. The variance regularizer $\mathcal L_{\mathrm{var}}$ discourages degenerate representations.

After establishing the state-level context space, we associate each normal response with a local state-compatible region rather than a single paired context point. For sample $i$, let $\mathcal A_i^{\mathrm{st}} =\mathcal P_i^{\mathrm{st}}\cup\{i\}$ denote its state neighborhood. We summarize this neighborhood by a sample-specific state anchor $\mu_i^{\mathrm{st}}$, computed as a similarity-weighted aggregation of its context embeddings:
\begin{equation}
\begin{gathered}
\beta_{ij}^{\mathrm{st}} = \frac{ \exp\left( \operatorname{sim}(s_i,s_j)/\tau_s \right)}{ \sum_{k\in\mathcal A_i^{\mathrm{st}}} \exp\left( \operatorname{sim}(s_i,s_k)/\tau_s \right)},\\
\mu_i^{\mathrm{st}} = \operatorname{Norm} \left( \sum_{j\in\mathcal A_i^{\mathrm{st}}} \beta_{ij}^{\mathrm{st}}c_j^{\mathrm{st}} \right),
\end{gathered}
\label{eq:state_anchor}
\end{equation}
where $\beta_{ij}^{\mathrm{st}}$ assigns larger weights to contexts whose state descriptors are more similar to $s_i$, while $\tau_s$ controls the concentration of the weights. Thus, $\mu_i^{\mathrm{st}}$ represents the local state-compatible region and serves as the regional target for response $r_i$.

Guided by these anchors, we pull each response toward its own state-compatible region and repel it from regions associated with state-dissimilar contexts:
\begin{equation}
\begin{aligned}
\mathcal L_{\mathrm{assoc}}^{\mathrm{st}} = \frac{1}{|\mathcal B|} \sum_{i\in\mathcal B} 
\Bigg[ 
&\left[ d\left( r_i,\operatorname{sg}(\mu_i^{\mathrm{st}}) \right) - m_r^+ \right]_+^2
\\
+
&\frac{\lambda_r}{|\mathcal N_i^{\mathrm{st}}|} \sum_{j\in\mathcal N_i^{\mathrm{st}}} \left[ m_r^- - d\left( r_i,\operatorname{sg}(\mu_j^{\mathrm{st}}) \right) \right]_+^2 \Bigg].
\end{aligned}
\label{eq:state_association}
\end{equation}
The stop-gradient operation $\operatorname{sg}(\cdot)$ blocks gradients from the response association objective to the context anchors, preventing the association objective from directly altering the learned context geometry. The complete state-level objective is
\begin{equation}
\mathcal L_{\mathrm{st}} = \mathcal L_{\mathrm{str}}^{\mathrm{st}}
+
\lambda_{sr}\mathcal L_{\mathrm{assoc}}^{\mathrm{st}},
\label{eq:state_level_objective}
\end{equation}
where $\lambda_{sr}$ balances context structuring and state-response association. Optimizing $\mathcal L_{\mathrm{st}}$ jointly establishes stable state-level regions and associates normal responses with their compatible regions, providing the coarse structure for subsequent evolution-guided refinement.

\begin{table*}[t]
\centering
\small
\setlength{\tabcolsep}{1mm} 
\begin{tabular}{@{}c|c|*{11}{c}@{}}
\toprule
Dataset & Metric & \textbf{CoRE} & CAROTS & PaAno & IGAD & GBOC & CrossAD & CATCH & DADA & ScatterAD & MEMTO & RTdetector \\
\midrule
\multirow{3}{*}{SWaT} & V-P & \textbf{65.81} & \underline{63.06} & 29.56 & 44.52 & 50.06 & 48.25 & 24.17 & 43.45 & 19.18 & 30.12 & 30.92 \\
 & V-R & \textbf{86.28} & 79.32 & \underline{86.06} & 64.11 & 77.29 & 78.82 & 46.24 & 76.12 & 52.14 & 74.43 & 61.88 \\
 & Aff-F1 & \textbf{85.63} & 74.31 & 71.05 & 72.95 & 72.11 & \underline{77.53} & 75.47 & 74.96 & 71.91 & 69.51 & 69.78 \\
\midrule
\multirow{3}{*}{PSM} & V-P & \textbf{71.96} & \underline{67.99} & 24.47 & 60.39 & 54.59 & 56.02 & 43.66 & 47.31 & 52.91 & 45.19 & 42.04 \\
 & V-R & \textbf{84.19} & \underline{80.19} & 69.64 & 78.83 & 76.77 & 72.09 & 63.99 & 66.95 & 57.64 & 62.96 & 72.32 \\
 & Aff-F1 & \textbf{88.32} & 79.99 & 71.72 & 73.68 & 72.49 & \underline{86.65} & 85.97 & 82.29 & 81.08 & 72.21 & 84.01 \\
\midrule
\multirow{3}{*}{SMD} & V-P & \textbf{48.89} & 43.94 & 13.28 & \underline{47.01} & 36.61 & 23.71 & 15.90 & 16.93 & 16.56 & 7.74 & 16.30 \\
 & V-R & \textbf{90.42} & 87.37 & 82.83 & \underline{88.12} & 85.44 & 85.22 & 79.79 & 78.29 & 62.63 & 59.11 & 76.25 \\
 & Aff-F1 & \textbf{90.07} & 79.16 & 81.48 & 81.20 & \underline{89.48} & 85.77 & 84.78 & 85.10 & 81.46 & 76.98 & 85.37 \\
\midrule
\multirow{3}{*}{MSL} & V-P & \textbf{35.02} & 28.22 & 16.60 & 25.12 & 27.15 & \underline{32.27} & 25.69 & 30.61 & 19.16 & 17.40 & 17.68 \\
 & V-R & \textbf{84.13} & 71.68 & 73.75 & 69.76 & 73.97 & \underline{80.90} & 73.51 & 77.64 & 65.49 & 56.71 & 63.59 \\
 & Aff-F1 & \underline{87.88} & 82.91 & \textbf{89.14} & 82.64 & 85.82 & 78.41 & 73.96 & 79.26 & 69.91 & 83.14 & 64.91 \\
\midrule
\multirow{3}{*}{SMAP} & V-P & \textbf{31.45} & \underline{28.27} & 24.68 & 26.82 & 26.04 & 15.72 & 15.54 & 15.84 & 11.44 & 16.86 & 13.62 \\
 & V-R & \textbf{69.81} & 68.55 & 65.94 & \underline{69.09} & 66.64 & 63.57 & 54.35 & 61.24 & 50.37 & 56.04 & 52.24 \\
 & Aff-F1 & \textbf{87.92} & 81.83 & 84.81 & 79.73 & \underline{86.41} & 77.03 & 69.96 & 76.07 & 68.61 & 80.05 & 62.49 \\
 \midrule
\multicolumn{2}{@{}c|}{\#1 Count}
& \textbf{14} & 0 & 1 & 0 & 0 & 0 & 0 & 0 & 0 & 0 & 0 \\
\bottomrule
\end{tabular}
\caption{Overall results on five datasets. VUS-PR (V-P), VUS-ROC (V-R), and Affiliation-F1 (Aff-F1) are reported. The best and second-best results are highlighted in \textbf{bold} and \underline{underline}.}
\label{tab:main-results}
\end{table*}



\begin{table}[t]
\centering
\small
\setlength{\tabcolsep}{2pt}
\begin{tabular*}{\columnwidth}{
@{}c@{\hspace{2pt}}|@{\hspace{3pt}}l@{\hspace{3pt}}|
@{\extracolsep{\fill}}ccc@{}
}
\toprule
 & Variant & SWaT & PSM & SMD \\
\midrule
\multirow{3}{*}{Retrieval}
& Global & 35.46 & 51.33 & 21.72 \\
& State only & 53.44 & 60.89 & 43.55 \\
& Joint learning & 51.65 & 58.07 & 44.11 \\
\midrule
\multirow{2}{*}{Scoring}
& $s_{\mathrm{ref}}$ only & 52.91 & 64.73 & 43.50 \\
& $s_{\mathrm{com}}$ only & 36.72 & 45.62 & 45.46 \\
\midrule
\multicolumn{2}{@{}c|}{\textbf{CoRE (Full)}}
& \textbf{65.81} & \textbf{71.96} & \textbf{48.89} \\
\bottomrule
\end{tabular*}
\caption{Ablation results of retrieval strategies and 
scoring criteria (V-P).}
\label{tab:retrieval_score_ablation}
\end{table}
\begin{table}[t]
\centering
\small
\setlength{\tabcolsep}{6pt}
\begin{tabular*}{0.85\columnwidth}{@{\extracolsep{\fill}}lccc@{}}
\toprule
Setting & PaAno & GBOC & CrossAD \\
\midrule
Original & 29.56 & 50.06 & 48.25 \\
w/ Retrieval
& \textbf{54.93}
& \textbf{56.88} 
& \textbf{59.31}  \\
\bottomrule
\end{tabular*}
\caption{Retrieval-enhanced results for other baselines on SWaT (V-P).}
\label{tab:retrieval_generalization}
\end{table}

\subsubsection{Evolution-Guided Compatibility Refinement.}

Since state-level regions may still contain contexts with similar states but different evolution directions, we activate the evolution branch and refine both the context geometry and response associations within each state-compatible region. To preserve the coarse structure, we constrain each refined context embedding around its state anchor:
\begin{equation}
\mathcal L_{\mathrm{anc}} = \frac{1}{|\mathcal B|} \sum_{i\in\mathcal B}
\left[d\left(c_i^{\mathrm{ev}}, \operatorname{sg}(\mu_i^{\mathrm{st}})\right) - m_a\right]_+^2,
\label{eq:evolution_anchor_constraint}
\end{equation}
where $m_a$ bounds the allowable deviation from the state-level region. Then we derive an evolution descriptor $e_i=\operatorname{Norm}(\bar z_i^E)$ and use it to mine the $K_e^+$ most similar and $K_e^-$ least similar contexts within $\mathcal A_i^{\mathrm{st}}\setminus\{i\}$, forming $\mathcal P_i^{\mathrm{ev}}$ and $\mathcal N_i^{\mathrm{ev}}$, respectively. By applying the margin-bounded objective in Eq.~\eqref{eq:state_structuring} to $c_i^{\mathrm{ev}}$ with these neighborhoods, we obtain $\mathcal L_{\mathrm{str}}^{\mathrm{ev}}$. It explicitly organizes the contexts according to their evolution within each coarse state region.

Finally, we define $\mathcal A_i^{\mathrm{ev}} =\mathcal P_i^{\mathrm{ev}}\cup\{i\}$ and construct the evolution-aware anchor $\mu_i^{\mathrm{ev}}$ analogously to Eq.~\eqref{eq:state_anchor} by replacing $(s,c^{\mathrm{st}},\tau_s)$ with $(e,c^{\mathrm{ev}},\tau_e)$. The corresponding response-association loss $\mathcal L_{\mathrm{assoc}}^{\mathrm{ev}}$ is obtained from Eq.~\eqref{eq:state_association} by replacing $(\mu^{\mathrm{st}},\mathcal N^{\mathrm{st}})$ with $(\mu^{\mathrm{ev}},\mathcal N^{\mathrm{ev}})$. The overall refinement objective is
\begin{equation}
\mathcal L_{\mathrm{ref}} = \lambda_a\mathcal L_{\mathrm{anc}} + \mathcal L_{\mathrm{str}}^{\mathrm{ev}} + \lambda_{er}\mathcal L_{\mathrm{assoc}}^{\mathrm{ev}}.
\label{eq:evolution_refinement}
\end{equation}
These objectives preserve the coarse state regions while refining context-response compatibility according to local evolution differences.

\subsection{Retrieval-based Anomaly Criterion}
\label{sec3_4_detection}

After compatibility learning, normal responses are organized according to the contexts under which they occur. We maintain a compact set of normal responses as a reference bank, and detect anomalies by retrieving context-compatible references and evaluating the test response against them.

\subsubsection{Compatible Reference Retrieval.}

Following PaAno~\cite{park2026paano}, we construct a compact response memory
\begin{equation}
\mathcal M = \left\{ (r_j,Z_j^R) \right\}_{j=1}^{M},
\end{equation}
where $r_j$ is used for compatibility-based retrieval, while $Z_j^R$ retains the variable-level response representation for subsequent comparison. Given a test pair $(C_t,R_t)$, we use the evolution-aware context embedding $c_t^{\mathrm{ev}}$ as the query and retrieve the $K_m$ most compatible responses:
\begin{equation}
\begin{gathered}
\mathcal I_t = \operatorname{TopK}_{j \in \{1,\ldots,M\}} \left(\operatorname{sim}(c_t^{\mathrm{ev}},r_j), K_m \right),\\
\mathcal M_t = \left\{ (r_j,Z_j^R) \mid j\in\mathcal I_t \right\}.
\end{gathered}
\label{eq:compatible_retrieval}
\end{equation}
This operation restricts the global references to responses compatible with the current contextual state and evolution.

\subsubsection{Compatibility-Aware Anomaly Scoring.}

During inference, we evaluate the test pair using two complementary scores:
\begin{equation}
\begin{gathered}
s_{\mathrm{ref}}(t) = \operatorname{SoftMin}_{\tau_m} \left( \left\{ d_R(Z_t^R,Z_j^R) \mid j\in\mathcal I_t \right\} \right),\\
s_{\mathrm{com}}(t) = d(r_t,c_t^{\mathrm{ev}}),
\end{gathered}
\label{eq:anomaly_score}
\end{equation}
where $s_{\mathrm{ref}}(t)$ measures the deviation from the retrieved normal responses, and the soft minimum allows any compatible normal mode to explain the test response. Meanwhile, $s_{\mathrm{com}}(t)$ measures the distance between the response and its context within the compatibility space.

The final anomaly score is obtained by combining these two components:
\begin{equation}
s(t) = \widetilde{s}_{\mathrm{ref}}(t) + \lambda_c\widetilde{s}_{\mathrm{com}}(t),
\end{equation}
where $\widetilde{s}_{\mathrm{ref}}$ and $\widetilde{s}_{\mathrm{com}}$ denote scores normalized using statistics estimated from normal training data. A high final score indicates that the response either deviates from its compatible normal
references or is inconsistent with its preceding context.

\section{Experiments}
\label{sec4_experiments}

\subsubsection{Datasets.}
We evaluate our method on five widely used real-world MTSAD benchmarks: MSL and SMAP from NASA~\cite{hundman2018MSL_SMAP}, PSM~\cite{abdulaal2021psm}, SMD~\cite{su2019omnianomaly}, and SWaT~\cite{mathur2016swat}. These datasets cover diverse application scenarios, including spacecraft telemetry, server monitoring, and industrial control systems.

\subsubsection{Baselines and Metrics.} We have selected 10 state-of-the-art MTSAD models as our baselines, including CAROTS~\cite{kim2025causality}, PaAno~\cite{park2026paano}, IGAD~\cite{sun2026igad}, GBOC~\cite{shen2026GBOC}, CrossAD~\cite{li2025crossad}, CATCH~\cite{wu2025catch}, DADA~\cite{shentu2025dada}, ScatterAD~\cite{yin2026scatterad}, MEMTO~\cite{song2023memto} and RTdetector~\cite{RTdetector2025Liu}. The MTSAD performance is evaluated using VUS-PR, VUS-ROC, and Aff-F1 scores. 

\subsubsection{Implementation Details.}
All experiments are implemented in PyTorch 2.9.0 and run on a single NVIDIA RTX 5070 Ti GPU. Across datasets, we set the window length to $L=64$, each context contains $H=4$ historical windows sampled with a context stride of $\delta=32$. We further set $K_m=128$, $\lambda_c=0.2$, and the memory ratio to $10\%$ by default. Other baselines were evaluated under identical experimental conditions, utilizing their recommended configurations to achieve optimal performance.


\subsection{Main Results}
\label{sec4_main_results}

As shown in Table~\ref{tab:main-results}, CoRE achieves either first (14/15) or second (1/15) rank across all dataset-metric combinations, demonstrating consistently superior anomaly detection performance. Notably, CoRE achieves more pronounced gains in VUS-PR, suggesting that restricting the matching scope to context-compatible references reduces interference from irrelevant references and yields more discriminative anomaly scores. 

The gains arise from three complementary designs. Context-conditioned retrieval excludes misleading references from incompatible operating contexts, while coarse-to-fine compatibility learning further distinguishes responses associated with similar states but different evolution trends. Finally, the dual-score criterion combines deviation from compatible references with direct context-response incompatibility, enabling the detection of both response-level deviations and context-dependent anomalies.

\begin{figure}[t]
    \centering
    \includegraphics[width=0.48\textwidth]{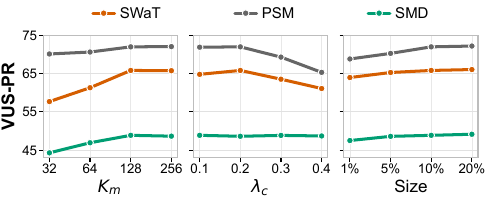}
    \caption{Sensitivity results of main parameters (V-P).}
    \label{fig:sensitivity}
\end{figure}

\subsection{Ablation Analysis}
\label{sec4_ablation_results}

Table~\ref{tab:retrieval_score_ablation} evaluates different retrieval strategies and scoring components on three datasets. For reference retrieval, we compare unconstrained global matching (Global), state-conditioned retrieval (State only), direct joint learning of state and evolution cues (Joint learning), and the proposed coarse-to-fine refinement (CoRE). Global relies solely on $s_{\mathrm{ref}}$, whereas the other variants adopt dual scoring. Under matched scoring conditions, direct joint learning underperforms state-only retrieval on SWaT and PSM, suggesting that highly variable evolution cues may disrupt state-level compatibility. In contrast, CoRE consistently outperforms both variants by progressively refining state-level compatibility regions with evolution cues.

For anomaly scoring, $s_{\mathrm{ref}}$ provides the primary detection signal by measuring deviations from the retrieved compatible references. Although weaker when used alone, $s_{\mathrm{com}}$ captures context-response incompatibility that reference deviation may overlook. Combining the two scores consistently yields the best performance across all three datasets, demonstrating their complementarity.

We further incorporate context-compatible retrieval into PaAno and GBOC by restricting their reference matching scope, and into CrossAD by replacing its global prototypes with compatible references. As shown in Table~\ref{tab:retrieval_generalization}, the consistent performance gains demonstrate that compatibility-guided retrieval is not specific to CoRE and can benefit diverse anomaly detectors.

\subsection{Sensitivity Analysis}
\label{sec4_sensitivity}

In this section, we analyze the sensitivity of VUS-PR to three key hyperparameters: (i) the number of retrieved references $K_m$, (ii) the compatibility-score weight $\lambda_c$ and (iii) the reference bank size $\mathcal{M}$. As shown in Fig.~\ref{fig:sensitivity}, our model is relatively insensitive to $K_m$ and the memory size once they provide sufficient coverage of normal response patterns, indicating that a moderate retrieval scope and a compact memory are adequate. The model is comparatively more sensitive to $\lambda_c$: a moderate value provides a stable balance, whereas an excessive weight may cause the auxiliary compatibility score to dominate the stronger reference-deviation signal. 

\begin{figure}[t]
\centering
\begin{minipage}[t]{0.32\columnwidth}
\centering
\includegraphics[width=\linewidth, height=0.1\textheight]{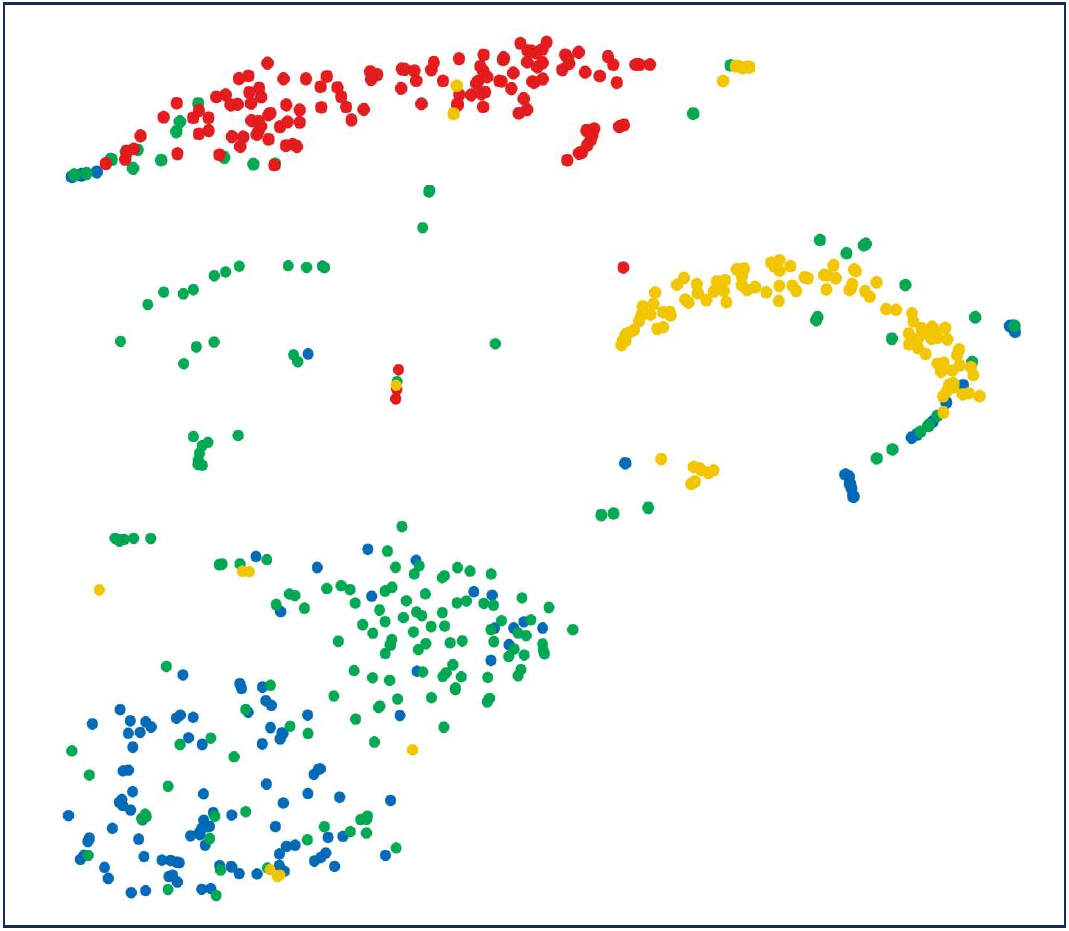}\\
(a) Initial Space
\end{minipage}
\hfill
\begin{minipage}[t]{0.32\columnwidth}
\centering
\includegraphics[width=\linewidth, height=0.1\textheight]{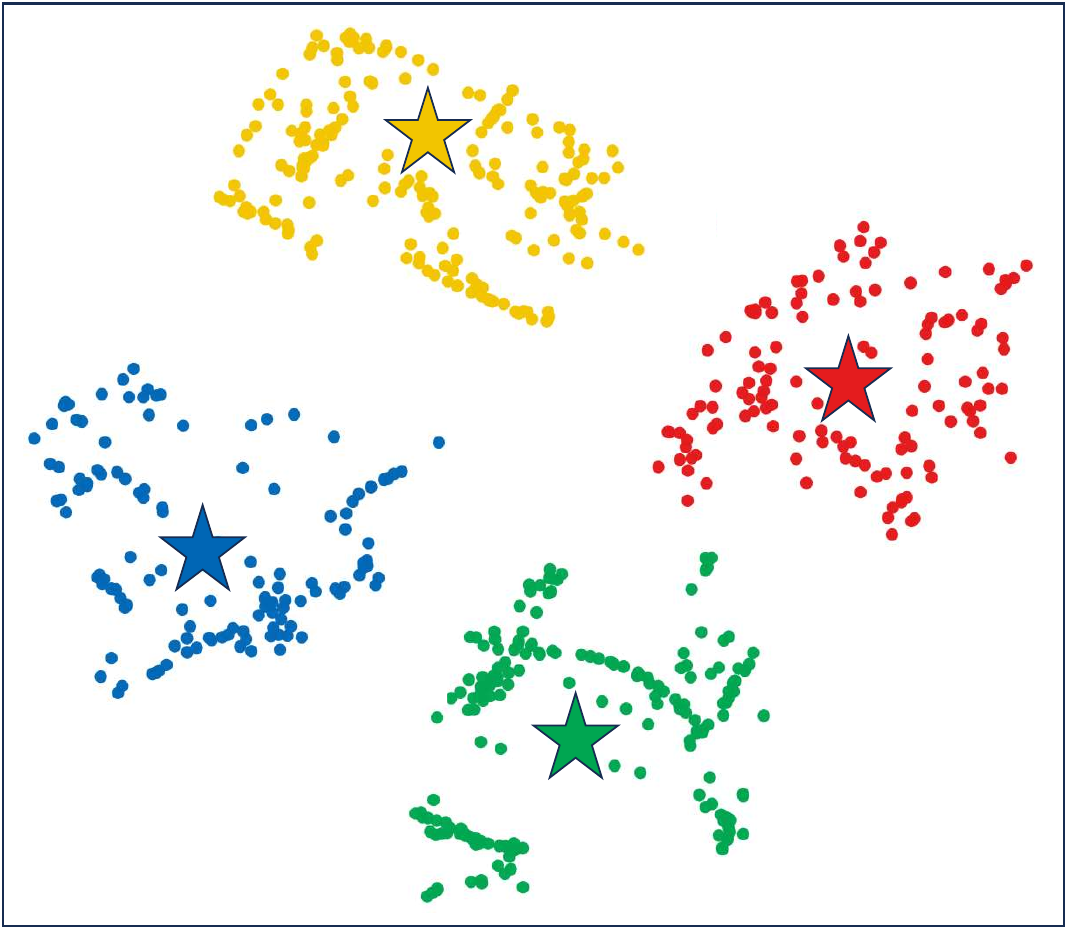}\\
(b) Coarse Space
\end{minipage}
\hfill
\begin{minipage}[t]{0.32\columnwidth}
\centering
\includegraphics[width=\linewidth, height=0.1\textheight]{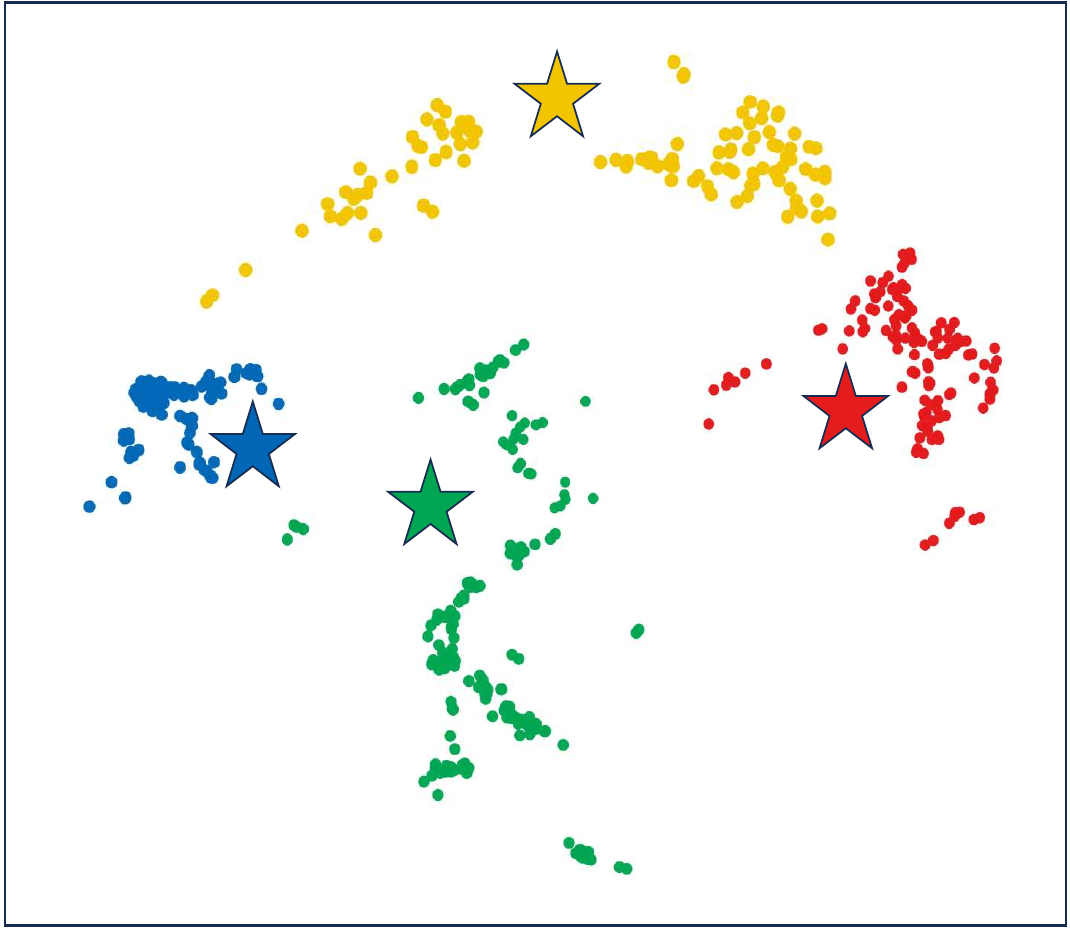}\\
(c) Refined Space
\end{minipage}
\caption{t-SNE visualizations of response embeddings in the compatibility space across different training stages.}
\label{fig:three-stages}
\end{figure}

\subsection{Qualitative Analysis with t-SNE Visualizations}
\begin{figure}[t]
    \centering
    \includegraphics[width=0.43\textwidth]{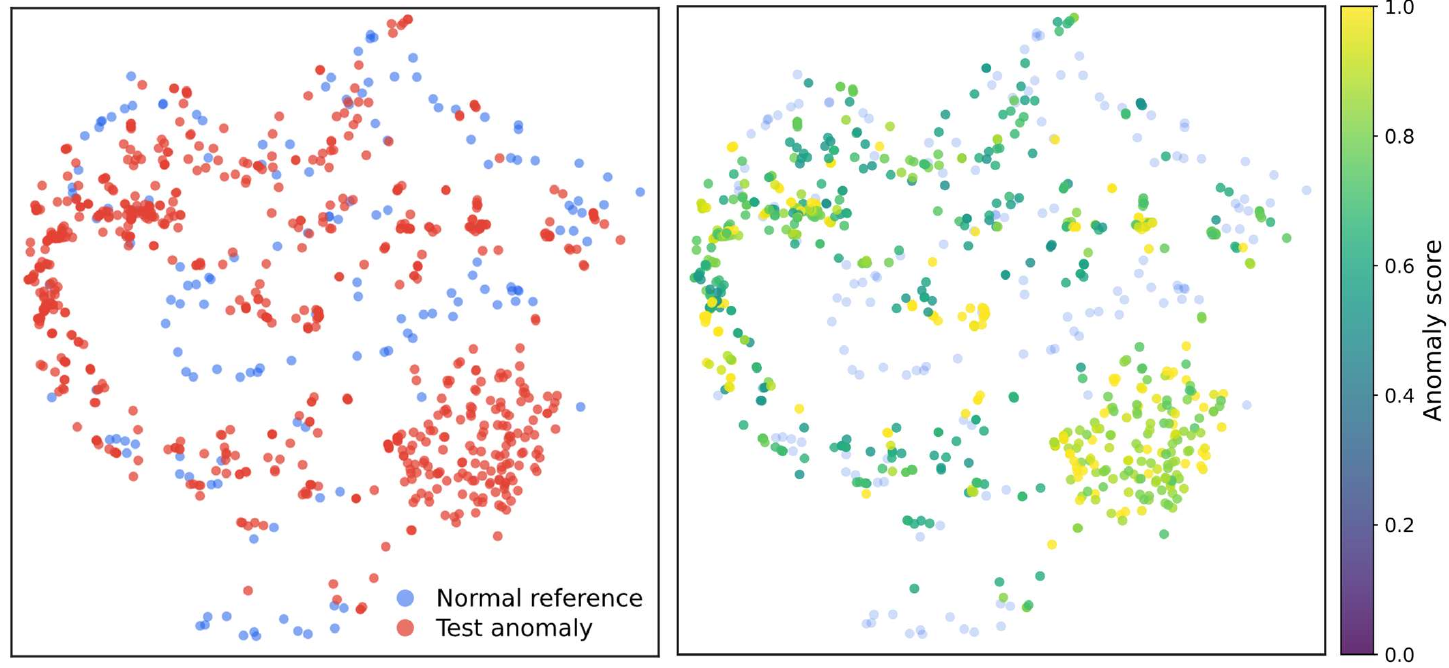}
    \caption{t-SNE visualizations of test response space. Left: label view; right: anomaly-score heatmap.}
    \label{fig:test-tsne}
\end{figure}

Figure~\ref{fig:three-stages} visualizes the evolution of response embeddings in the compatibility space during training, where colors denote coarse-state groups derived from contextual state descriptors and stars visualize representative local anchors. In the initial space, response embeddings are loosely distributed without clear group structure. State-level compatibility learning then pulls responses with similar contexts toward their corresponding coarse anchors, effectively separating distinct groups to form compact state-level clusters. Subsequently, evolution-guided refinement subdivides these clusters according to local evolution trends while preserving the coarse state structure. This progressive organization demonstrates how CoRE builds a coarse-to-fine compatibility space to retrieve highly context-consistent normal references.

Figure~\ref{fig:test-tsne} shows the embedding distribution (left) and anomaly scores (right) during inference. The left panel exhibits a severe overlap between test anomalies and normal references, exposing the limitations of global reference-based detection. Conversely, the right panel illustrates that by coupling contextual reference retrieval with compatibility-aware scoring, our method assigns high anomaly scores to these overlapped anomalies, enabling more accurate anomaly detection.

\section{Conclusion}
\label{sec5_conclusion}

This paper presents CoRE, a Context-Compatibility-guided Reference Retrieval framework for MTSAD. We address a critical limitation of the existing global reference matching paradigm: abnormal responses that appear globally normal but are contextually incompatible are easily overlooked. CoRE overcomes this by retrieving context-compatible references to mitigate misleading matches. Through evolution-refined compatibility learning and compatibility-aware dual scoring, CoRE learns reliable context-response associations and improves anomaly discrimination. Extensive experiments and visual analyses show that CoRE effectively mitigates misleading matches and outperforms SOTA baselines.

\section*{Acknowledgments}
This work is supported in part by the National Science Fund for Distinguished Young Scholars (No. 62325208), in part by the National Natural Science Foundation of China (No. 62572342, 62272339).

\bibliography{CoRE_arxiv_refs}

\clearpage

\section*{Appendix}
\appendix
\setcounter{secnumdepth}{2}
Our supplementary material includes the following sections:

\begin{itemize}
    \item \textbf{Section A: More Details for CoRE.} 
    Supplementary methodological details for Context-Response Encoding, Evolution-Refined Compatibility Learning, and Retrieval-Based Anomaly Detection.

    \item \textbf{Section B: More Details for Experiment Settings.}
    Detailed descriptions of the datasets, implementation, and hyperparameter settings.

    \item \textbf{Section C: Additional Experiment Results.}
    Results and analyses for additional experiments.
\end{itemize}

\section{More Details for CoRE}
\label{CoRE_details}

\subsection{Context-Response Encoding Details}

This section supplements the architectural details omitted from Context-Response Encoding section. Since the context and evolution
representations have been formally defined in the main paper, we focus on the internal operations of the response encoder and the implementation of the lightweight projection heads.

\subsubsection{Window Construction and Normalization}

Given a context-response pair $(C_t,R_t)$, adjacent windows are separated by a context stride $\delta$. When $\delta<L$, they overlap by $L-\delta$ time steps. The default setting $\delta=L/2$ provides partially overlapping windows to capture continuous inter-window evolution. The total temporal span of each context-response pair is $L+H\delta$.

RevIN is applied independently to each window, with the mean and variance computed separately for each variable along the temporal dimension, rather than jointly over the context-response pair.

\subsubsection{Temporal Feature Extraction.}

For each normalized variable sequence $\widetilde R_{t,i}$, the shared temporal stem employs a sequence of one-dimensional convolutional blocks with progressively increasing dilation factors. Each convolution is followed by a nonlinear activation and dropout, allowing the encoder to capture temporal patterns at different receptive-field scales. The resulting feature map is aggregated along the temporal dimension:
\begin{equation}
h_{t,i}^{\mathrm{temp}}
=
\operatorname{GAP}_{T}
\left(
\phi_{\mathrm{TCN}}(\widetilde R_{t,i})
\right)
\in\mathbb{R}^{d_h},
\label{eq:app_temporal_stem}
\end{equation}
where $\operatorname{GAP}_{T}(\cdot)$ denotes temporal global
average pooling.

Since the temporal stem is shared across all variables, we
associate each variable with a learnable identity embedding
$v_i\in\mathbb{R}^{d_h}$:
\begin{equation}
h_{t,i}^{0}
=
h_{t,i}^{\mathrm{temp}}+v_i.
\label{eq:app_variable_embedding}
\end{equation}
This design preserves variable-specific semantics without
requiring an independent temporal encoder for each variable.

\subsubsection{Adaptive Variable Dependency Learning.}

The adaptive dependency matrix is parameterized using learnable
query and key embeddings rather than directly optimized as an
unconstrained matrix. Let
$q_i,k_i\in\mathbb{R}^{d_g}$ denote the $\ell_2$-normalized query
and key embeddings of variable $i$. The directed relation score
from variable $j$ to variable $i$ is computed as
\begin{equation}
a_{ij}
=
\frac{q_i^\top k_j}{\tau_g},
\qquad i\neq j,
\label{eq:app_variable_relation}
\end{equation}
where $\tau_g$ controls the concentration of the relation
distribution. Self-connections are excluded because the original
variable feature is retained by the subsequent residual update.

To suppress weak or noisy dependencies, only the variables with
the largest relation scores are retained for each target variable:
\begin{equation}
\mathcal N_i^g
=
\operatorname{TopK}_{j\neq i}(a_{ij}).
\label{eq:app_graph_neighborhood}
\end{equation}
The sparse dependency weights are then normalized within this
neighborhood:
\begin{equation}
A_{ij}
=
\begin{cases}
\displaystyle
\frac{\exp(a_{ij})}
{\sum_{k\in\mathcal N_i^g}\exp(a_{ik})},
& j\in\mathcal N_i^g,\\[8pt]
0, & \text{otherwise}.
\end{cases}
\label{eq:app_adaptive_dependency}
\end{equation}
Accordingly, $A\in\mathbb{R}^{N\times N}$ represents a sparse
directed dependency graph learned jointly with the response
encoder.

\subsubsection{Gated Residual Message Passing.}

Given the learned dependency matrix, cross-variable information
for the $i$-th variable is aggregated as
\begin{equation}
m_{t,i}
=
\sum_{j\in\mathcal N_i^g}
A_{ij}
W_v\operatorname{LN}(h_{t,j}^{0}),
\label{eq:app_dependency_message}
\end{equation}
where $\operatorname{LN}(\cdot)$ denotes layer normalization and
$W_v$ is a learnable value transformation.

Because the relevance of cross-variable information may vary
across response windows, a data-dependent gate controls the
magnitude of the message update:
\begin{equation}
g_{t,i}
=
\sigma
\left(
W_g
[h_{t,i}^{0}\Vert m_{t,i}]
+b_g
\right),
\label{eq:app_message_gate}
\end{equation}
where $\Vert$ denotes concatenation and $\sigma(\cdot)$ is the
sigmoid function. The temporal feature and dependency message are
combined through a gated residual update:
\begin{equation}
\widetilde h_{t,i}
=
\operatorname{LN}
\left(
h_{t,i}^{0}
+
g_{t,i}W_m m_{t,i}
\right).
\label{eq:app_gated_message_update}
\end{equation}
Finally, a nonlinear output projection produces the response
representation used in the main paper:
\begin{equation}
z_{t,i}^{R}
=
\phi_R(\widetilde h_{t,i}).
\label{eq:app_response_projection}
\end{equation}
The residual formulation preserves the original temporal pattern,
while the gate selectively incorporates complementary information
from dependent variables.

\subsubsection{Lightweight Projection and Auxiliary Heads}
\label{app:lightweight_heads}

The context projection $\phi_C$ applies layer normalization
followed by a lightweight multilayer perceptron with nonlinear
activation and dropout. The evolution projection $\phi_E$ adopts
the same variable-wise structure to map the concatenated overall
and recent changes into the evolution representation. Their
parameters are shared across variables.

The compatibility projection heads $\psi_R$, $\psi_C$, and
$\psi_E$ are implemented as separate nonlinear mappings with a
common output dimension, enabling response, contextual-state, and
evolution representations to be compared in the shared
compatibility space. The heads do not share parameters because
their inputs characterize different aspects of the
context-response pair.

The auxiliary response decoder $\omega_R$ maps each variable-wise
response representation back to its temporal sequence, whereas
the context predictor $\omega_C$ maps each variable-wise context
representation to the representation of its paired response. Both
heads operate independently on each variable while sharing their
parameters across variables, and are removed after encoder
pretraining.

\subsection{Evolution-Refined Compatibility Learning Details}
\label{app:compatibility_learning}

This section supplements the details omitted from the
Evolution-Refined Compatibility Learning section. Specifically,
we define the variance regularizer, explicitly formulate the
evolution-level objectives, and clarify the sequential
optimization procedure.

\subsubsection{Variance Regularization}
\label{app:variance_regularization}

The variance regularizer $\mathcal L_{\mathrm{var}}$ prevents the state-only context
embeddings from collapsing into a narrow subspace. For each
embedding dimension $\ell$, we compute its standard deviation
across the mini-batch:
\begin{equation}
\sigma_{\ell}^{\mathrm{st}}
=
\sqrt{
\frac{1}{|\mathcal B|}
\sum_{i\in\mathcal B}
\left(
c_{i,\ell}^{\mathrm{st}}
-
\bar c_{\ell}^{\mathrm{st}}
\right)^2
+\epsilon
},
\qquad
\bar c_{\ell}^{\mathrm{st}}
=
\frac{1}{|\mathcal B|}
\sum_{i\in\mathcal B}
c_{i,\ell}^{\mathrm{st}}.
\label{eq:app_embedding_variance}
\end{equation}
The regularizer penalizes dimensions whose standard deviation
falls below a prescribed lower bound:
\begin{equation}
\mathcal L_{\mathrm{var}}
=
\frac{1}{d}
\sum_{\ell=1}^{d}
\left[
\gamma_v-\sigma_{\ell}^{\mathrm{st}}
\right]_+^2,
\label{eq:app_variance_regularizer}
\end{equation}
where $\gamma_v$ denotes the minimum desired standard deviation.
This constraint complements the pairwise structuring objective by
maintaining sufficient variation across embedding dimensions.

\subsubsection{Evolution-level Neighborhood Reconstruction}
\label{app:evolution_neighborhood}

Although evolution-guided refinement follows the same
nearest-farthest mining principle as state-level learning,
it reconstructs positive and negative pairs according to
evolution descriptors. For each mini-batch, the state-compatible
neighborhood $\mathcal A_i^{\mathrm{st}}$ is mined from
frozen state descriptors, independently of updates to the
compatibility projection heads. This neighborhood defines
the candidate scope within which evolution-level positive
and negative pairs are constructed:

\begin{equation}
\begin{aligned}
\mathcal P_i^{\mathrm{ev}}
&=
\operatorname{TopK}_{j\in
\mathcal A_i^{\mathrm{st}}\setminus\{i\}}
\left(
\operatorname{sim}(e_i,e_j),K_e^+
\right),\\
\mathcal N_i^{\mathrm{ev}}
&=
\operatorname{BottomK}_{j\in
\mathcal A_i^{\mathrm{st}}\setminus\{i\}}
\left(
\operatorname{sim}(e_i,e_j),K_e^-
\right).
\end{aligned}
\label{eq:app_evolution_mining}
\end{equation}
Thus, contexts that are compatible at the state level may still
form negative pairs when their evolution trends are inconsistent.

Using these newly mined neighborhoods, the evolution-refined
context embeddings are organized through
\begin{equation}
\begin{aligned}
\mathcal L_{\mathrm{str}}^{\mathrm{ev}}
=
\frac{1}{|\mathcal B|}
\sum_{i\in\mathcal B}
\Bigg[
&
\frac{1}{|\mathcal P_i^{\mathrm{ev}}|}
\sum_{j\in\mathcal P_i^{\mathrm{ev}}}
\left[
d(c_i^{\mathrm{ev}},c_j^{\mathrm{ev}})
-
m_e^+
\right]_+^2
\\
+
&
\frac{\lambda_e}{|\mathcal N_i^{\mathrm{ev}}|}
\sum_{j\in\mathcal N_i^{\mathrm{ev}}}
\left[
m_e^-
-
d(c_i^{\mathrm{ev}},c_j^{\mathrm{ev}})
\right]_+^2
\Bigg],
\end{aligned}
\label{eq:app_evolution_structuring}
\end{equation}
where $m_e^+<m_e^-$ denote the evolution-level positive and
negative margins, and $\lambda_e$ balances the negative-pair
term. By restricting neighborhood reconstruction to state-compatible
regions, this objective focuses on local evolution differences
rather than globally reorganizing the compatibility space.

\subsubsection{Evolution-Aware Anchor and Response Association}
\label{app:evolution_anchor_association}

For the evolution-compatible neighborhood
$\mathcal A_i^{\mathrm{ev}}
=\mathcal P_i^{\mathrm{ev}}\cup\{i\}$,
the aggregation weight of context $j$ is defined as
\begin{equation}
\beta_{ij}^{\mathrm{ev}}
=
\frac{
\exp\left(
\operatorname{sim}(e_i,e_j)/\tau_e
\right)
}{
\sum_{k\in\mathcal A_i^{\mathrm{ev}}}
\exp\left(
\operatorname{sim}(e_i,e_k)/\tau_e
\right)
}.
\label{eq:app_evolution_weight}
\end{equation}
The corresponding evolution-aware anchor is
\begin{equation}
\mu_i^{\mathrm{ev}}
=
\operatorname{Norm}
\left(
\sum_{j\in\mathcal A_i^{\mathrm{ev}}}
\beta_{ij}^{\mathrm{ev}}
c_j^{\mathrm{ev}}
\right).
\label{eq:app_evolution_anchor}
\end{equation}
Compared with the coarse state anchor, this refined anchor
represents a more specific compatibility subregion determined by
both contextual state and evolution trend.

The response embedding is then associated with its
evolution-compatible anchor while being separated from anchors
constructed from evolution-incompatible contexts:
\begin{equation}
\begin{aligned}
\mathcal L_{\mathrm{assoc}}^{\mathrm{ev}}
=
\frac{1}{|\mathcal B|}
\sum_{i\in\mathcal B}
\Bigg[
&
\left[
d\left(
r_i,
\operatorname{sg}(\mu_i^{\mathrm{ev}})
\right)
-
m_r^+
\right]_+^2
\\
+
&
\frac{\lambda_r}{|\mathcal N_i^{\mathrm{ev}}|}
\sum_{j\in\mathcal N_i^{\mathrm{ev}}}
\left[
m_r^-
-
d\left(
r_i,
\operatorname{sg}(\mu_j^{\mathrm{ev}})
\right)
\right]_+^2
\Bigg].
\end{aligned}
\label{eq:app_evolution_association}
\end{equation}
As in state-level learning, the stop-gradient operation prevents
the response-association objective from directly altering the
learned context anchors.

\subsubsection{Sequential Optimization Procedure}
\label{app:sequential_optimization}

After encoder pretraining, the encoders remain frozen throughout compatibility learning.
Consequently, both learning stages operate on fixed response, contextual-state, and evolution representations, while optimizing the corresponding compatibility projection heads.

In the state-level stage, we optimize $\psi_C$ and $\psi_R$
using $\mathcal L_{\mathrm{st}}$, while $\psi_E$ remains
inactive. State-level neighborhoods are mined within each
mini-batch according to the contextual state descriptors,
establishing coarse compatibility regions and their
response associations.

The refinement stage is initialized from the learned
state-level compatibility space and jointly optimizes
$\psi_C$, $\psi_E$, and $\psi_R$ using
$\mathcal L_{\mathrm{ref}}$. State-compatible neighborhoods
are mined from frozen state descriptors, within which
positive and negative pairs are reconstructed according
to evolution descriptors.

The stop-gradient operation in $\mathcal L_{\mathrm{anc}}$
prevents the preservation loss from directly updating the
state anchors through its target branch, but does not
require the anchors to remain fixed throughout refinement.
The margin-based constraint discourages excessive deviations
from coarse state regions while allowing local evolution-guided
adaptation.

\subsection{Retrieval-Based Anomaly Criterion Details}
\label{app:retrieval_detection}

This section provides additional implementation details of the
compact response memory, anomaly-score computation, and temporal
aggregation.

\subsubsection{Response Memory Construction}
\label{app:response_memory}

After compatibility learning, we construct a compact memory from
normal training responses. For each response representation
$Z_j^R$, we first obtain its normalized vectorized feature:
\begin{equation}
u_j
=
\operatorname{Norm}
\left(
\operatorname{vec}(Z_j^R)
\right).
\label{eq:app_memory_feature}
\end{equation}
Following the memory ratio adopted in PaAno, we retain
10\% of normal training responses by default. We cluster
their normalized vectorized features to obtain representative
coverage of the normal response space. Rather than storing
the cluster centers, which may not correspond to real
observations, we retain the response closest to each center:
\begin{equation}
j_m
=
\arg\min_{j\in\mathcal C_m}
\left\|
u_j-\pi_m
\right\|_2,
\label{eq:app_memory_medoid}
\end{equation}
where $\pi_m$ and $\mathcal C_m$ denote the center and assigned
samples of the $m$-th cluster, respectively. The resulting memory is
\begin{equation}
\mathcal M
=
\left\{
\left(r_{j_m},Z_{j_m}^R\right)
\right\}_{m=1}^{M}.
\label{eq:app_compact_memory}
\end{equation}
Here, $r_{j_m}$ serves as the compatibility-based retrieval key,
whereas $Z_{j_m}^R$ retains the variable-wise response representation
for subsequent deviation measurement. The memory bank remains
fixed throughout inference and is queried solely by the context
embedding $c_t^{\mathrm{ev}}$, without directly using the observed
response embedding for reference selection.

\subsubsection{Anomaly Score Computation}
\label{app:score_computation}

Given the retrieved reference indices $\mathcal I_t$, we measure the
distance between the test response and each reference by averaging
the variable-wise cosine distances:
\begin{equation}
d_R(Z_t^R,Z_j^R)
=
\frac{1}{N}
\sum_{i=1}^{N}
\left(
1-
\frac{
(z_{t,i}^R)^\top z_{j,i}^R
}{
\|z_{t,i}^R\|_2\|z_{j,i}^R\|_2
}
\right).
\label{eq:app_response_distance}
\end{equation}
The reference-deviation score is then computed using a
temperature-controlled soft minimum:
\begin{equation}
s_{\mathrm{ref}}(t)
=
-\tau_m
\log
\left[
\frac{1}{|\mathcal I_t|}
\sum_{j\in\mathcal I_t}
\exp
\left(
-\frac{d_R(Z_t^R,Z_j^R)}{\tau_m}
\right)
\right].
\label{eq:app_softmin}
\end{equation}
This aggregation allows any compatible normal mode to explain the
test response while avoiding reliance on a single nearest reference.

Since the compatibility embeddings are $\ell_2$-normalized, the
context-response incompatibility score is computed as
\begin{equation}
s_{\mathrm{com}}(t)
=
1-r_t^\top c_t^{\mathrm{ev}}.
\label{eq:app_compatibility_score}
\end{equation}
Although reference retrieval is context-conditioned, a
context-incompatible response may still exhibit a small
distance to some retrieved references in the response space.
The compatibility score provides complementary evidence by
directly measuring context-response mismatch in the learned
compatibility space. Before fusion, both scores are normalized
using statistics estimated from normal training pairs.

\subsubsection{Temporal Score Aggregation}
\label{app:temporal_aggregation}

The criterion produces one anomaly score for each valid
context-response pair. Because adjacent response windows overlap,
a timestamp may receive scores from multiple windows. Let
\begin{equation}
\mathcal T_\tau
=
\left\{
t
\mid
t-L+1\leq\tau\leq t
\right\}
\end{equation}
denote the set of valid response windows covering timestamp $\tau$.
The timestamp-level score is obtained by
\begin{equation}
s_\tau
=
\frac{1}{|\mathcal T_\tau|}
\sum_{t\in\mathcal T_\tau}
s(t).
\label{eq:app_timestamp_score}
\end{equation}
This overlap averaging reduces local score fluctuations while
preserving the temporal resolution of the sliding-window detector.

\subsection{Algorithm Pseudocode}
Algorithm~\ref{alg:core_training} presents the pseudocode of the training procedure. Algorithm~\ref{alg:core_detection} presents the pseudocode of the anomaly detection.

\begin{algorithm*}[!t]
\caption{Training Procedure of CoRE}
\label{alg:core_training}
\begin{algorithmic}[1]
\REQUIRE Normal training series $\mathcal X$; window length $L$;
context length $H$; context stride $\delta$
\ENSURE Trained model $\Theta$; response memory $\mathcal M$;
score statistics $\Gamma$

\STATE Construct normal context-response pairs
$\mathcal D=\{(C_t,R_t)\}$ from $\mathcal X$.
\STATE Initialize response encoder $f_R$, context encoder $f_C$,
projection heads $\psi_R,\psi_C,\psi_E$, and auxiliary heads
$\omega_R,\omega_C$.

\STATE \textbf{// Encoder pretraining}
\FOR{iteration $=1$ to $T_R$}
    \STATE Sample responses $\mathcal B_R$ and update $f_R,\omega_R$
    by minimizing $\mathcal L_{\mathrm{rec}}$.
\ENDFOR
\STATE Freeze $f_R$ and encode all training windows into
response representations.
\FOR{iteration $=1$ to $T_C$}
    \STATE Sample context-response pairs $\mathcal B_C$ and update
    $f_C,\omega_C$ by minimizing $\mathcal L_{\mathrm{pred}}$.
\ENDFOR
\STATE Freeze $f_C$ and discard $\omega_R,\omega_C$.

\STATE \textbf{// State-level compatibility learning}
\FOR{iteration $=1$ to $T_{\mathrm{st}}$}
    \STATE Sample a mini-batch $\mathcal B$ and compute
    $\{s_i,c_i^{\mathrm{st}},r_i\}_{i\in\mathcal B}$.
    \STATE Mine $\mathcal P_i^{\mathrm{st}},\mathcal N_i^{\mathrm{st}}$
    and construct state anchors $\mu_i^{\mathrm{st}}$.
    \STATE Update $\psi_C,\psi_R$ by minimizing
    $\mathcal L_{\mathrm{st}}$.
\ENDFOR

\STATE \textbf{// Evolution-guided compatibility refinement}
\FOR{iteration $=1$ to $T_{\mathrm{ref}}$}
    \STATE Sample a mini-batch $\mathcal B$ and compute
    $\{e_i,c_i^{\mathrm{ev}},r_i\}_{i\in\mathcal B}$.
    \STATE Within each $\mathcal A_i^{\mathrm{st}}$, re-mine
    $\mathcal P_i^{\mathrm{ev}},\mathcal N_i^{\mathrm{ev}}$
    and construct refined anchors $\mu_i^{\mathrm{ev}}$.
    \STATE Update $\psi_C,\psi_E,\psi_R$ by minimizing
    $\mathcal L_{\mathrm{ref}}$.
\ENDFOR

\STATE Construct $\mathcal M=\{(r_j,Z_j^R)\}_{j=1}^{M}$ from
representative normal responses.
\STATE Estimate score-normalization statistics $\Gamma$ from
normal training pairs.
\STATE $\Theta\leftarrow\{f_R,f_C,\psi_R,\psi_C,\psi_E\}$.
\RETURN $\Theta,\mathcal M,\Gamma$.
\end{algorithmic}
\end{algorithm*}

\begin{algorithm*}[!h]
\caption{Anomaly Detection Procedure of CoRE}
\label{alg:core_detection}
\begin{algorithmic}[1]
\REQUIRE Trained model $\Theta$; normal response memory
$\mathcal M=\{(r_j,Z_j^R)\}_{j=1}^{M}$; score statistics
$\Gamma$; test series $\mathcal X^{\mathrm{test}}$
\ENSURE Timestamp-level anomaly scores $\{s_\tau\}$

\STATE Construct test context-response pairs
$\mathcal D^{\mathrm{test}}=\{(C_t,R_t)\}$.
\STATE Initialize score sets $\mathcal S_\tau\leftarrow\varnothing$
for all timestamps $\tau$.

\FOR{each $(C_t,R_t)\in\mathcal D^{\mathrm{test}}$}
    \STATE Compute $Z_t^R$, $Z_t^C$, and $Z_t^E$ using the frozen encoders.
    \STATE Compute response embedding $r_t$ and refined context
    embedding $c_t^{\mathrm{ev}}$.
    \STATE $\mathcal I_t\leftarrow K_m$ responses in $\mathcal M$
    most compatible with $c_t^{\mathrm{ev}}$.
    \STATE $s_{\mathrm{ref}}(t)\leftarrow
    \operatorname{SoftMin}_{j\in\mathcal I_t}
    d_R(Z_t^R,Z_j^R)$.
    \STATE $s_{\mathrm{com}}(t)\leftarrow d(r_t,c_t^{\mathrm{ev}})$.
    \STATE Normalize $s_{\mathrm{ref}}(t)$ and $s_{\mathrm{com}}(t)$
    using $\Gamma$.
    \STATE $s(t)\leftarrow
    \widetilde s_{\mathrm{ref}}(t)
    +\lambda_c\widetilde s_{\mathrm{com}}(t)$.
    \STATE Add $s(t)$ to $\mathcal S_\tau$ for every timestamp
    $\tau$ covered by $R_t$.
\ENDFOR

\FOR{each timestamp $\tau$}
    \STATE $s_\tau\leftarrow
    |\mathcal S_\tau|^{-1}\sum_{s\in\mathcal S_\tau}s$.
\ENDFOR
\RETURN $\{s_\tau\}$.
\end{algorithmic}
\end{algorithm*}

\section{More Details for Experiments}

\subsection{Dataset Details}
\label{sec:dataset_details}
\begin{table}[t]
\caption{Statistical summary of five real-world datasets.}
\label{table:dataset}
\centering
\resizebox{\columnwidth}{!}{
\begin{tabular}{@{}cccccc@{}}
\toprule
Dataset & Train      & Test     & Dimension  & Anomalies (\%)  & Domain\\ \midrule
MSL     & 58,317    & 73,729   & 55         & 10.48            & Spacecraft \\
SMAP    & 135,183    & 427,617  & 25         & 12.83            & Spacecraft  \\
PSM     & 132,481    & 87,841   & 25         & 27.76           & Server Machine \\
SMD     & 708,405  & 708,420  & 38         & 4.16            & Server Machine  \\
SWaT    & 495,000    & 449,919  & 51         & 12.14            & Water Treatment \\ 
\bottomrule
\end{tabular} }
\label{table: dataset}
\end{table}
To extensively evaluate the performance of CoRE, we conducted experiments on five widely-used real-world benchmark datasets: MSL, SMAP~\cite{hundman2018MSL_SMAP}, PSM~\cite{abdulaal2021psm}, SMD~\cite{su2019omnianomaly}, and SWaT~\cite{mathur2016swat}. These datasets span diverse domains including spacecraft monitoring, server machine maintenance, and water treatment processes, featuring high-dimensional multivariate time series with complex non-stationary characteristics. As summarized in Table~\ref{table:dataset}, these datasets vary significantly in scale, dimensionality, and anomaly proportions, providing a robust testbed for assessing model generalization. For instance, the SWaT dataset represents a continuous industrial process with 51 sensor channels, while the SMD dataset contains 28 sub-datasets and over 700,000 training observations. The anomaly ratios also differ widely, ranging from 4.16\% in SMD to 27.76\% in PSM, which challenges the model to maintain stable detection performance across different imbalance levels.

\begin{table*}[!t]
\centering
\small
\setlength{\tabcolsep}{5pt}
\renewcommand{\arraystretch}{1.06}
\begin{tabularx}{0.94\textwidth}{
@{}
>{\raggedright\arraybackslash}p{2.0cm}
>{\centering\arraybackslash}p{2.0cm}
>{\raggedright\arraybackslash}X
@{}
}
\toprule
Method & Venue & Official Repository \\
\midrule
CAROTS
& ICML'25
& \url{https://github.com/kimanki/CAROTS} \\

PaAno
& ICLR'26
& \url{https://github.com/jinnnju/PaAno} \\

IGAD
& NeurIPS'25
& \url{https://github.com/ProEcho1/Idempotent-Generation-for-Anomaly-Detection-IGAD} \\

GBOC
& AAAI'26
& \url{https://github.com/notshine/GBOC} \\

CrossAD
& NeurIPS'25
& \url{https://github.com/decisionintelligence/CrossAD} \\

CATCH
& ICLR'25
& \url{https://github.com/decisionintelligence/CATCH} \\

DADA
& ICLR'25
& \url{https://github.com/iambowen/DADA} \\

ScatterAD
& NeurIPS'25
& \url{https://github.com/jk-sounds/ScatterAD} \\

MEMTO
& NeurIPS'23
& \url{https://github.com/gunny97/MEMTO} \\

RTdetector
& IJCAI'25
& \url{https://github.com/CSUFUNLAB/RTdetector} \\
\bottomrule
\end{tabularx}
\caption{Official repositories of the compared baselines.}
\label{tab:baseline_codebases}
\end{table*}










\begin{table}[t]
\centering
\footnotesize
\setlength{\tabcolsep}{3.5pt}
\renewcommand{\arraystretch}{1.08}
\begin{tabularx}{\columnwidth}{
@{}
>{\raggedright\arraybackslash}p{0.38\columnwidth}
>{\raggedright\arraybackslash}X
@{}
}
\toprule
Category & Setting \\
\midrule

Input
&
$L=64$, $H=4$, $\delta=32$
\\

Representation
&
$d_R=d_C=d_E=d=64$
\\

State learning
&
$K_s^{\pm}=48$, $\tau_s=0.1$
\\

Evolution refinement
&
$K_e^{\pm}=24$, $\tau_e=0.1$
\\

Refinement and regularization
&
$m_a=0.2$, $\lambda_v=0.1$
\\

Encoder pretraining
&
8 epochs; batch 512; LR $10^{-3}$
\\

Compatibility learning
&
20 epochs per step; batch 256;
LR $10^{-3}/10^{-4}$ (state/evolution)
\\

Reference retrieval
&
Memory ratio $10\%$; $K_m=128$; $\tau_m=0.1$
\\

Score fusion
&
$\lambda_c=0.2$
\\

\bottomrule
\end{tabularx}
\caption{Key implementation settings of CoRE.}
\label{tab:core_hyperparameters}
\end{table}

\subsection{Baseline Details}
\label{sec:baseline_details}

For all baseline comparisons, we use the official implementations
whenever available and adopt the dataset-specific hyperparameter
configurations recommended in the corresponding papers or released
codebases. When multiple configurations are provided, we follow the
setting associated with the evaluated dataset and the original
training and inference protocols.
The official implementations are summarized in
Table~\ref{tab:baseline_codebases}.

\subsection{Metric Details}
\label{sec:metric_details}

\begin{table*}[!t]
\centering
\small

{
\renewcommand{\arraystretch}{1.00}

\begin{tabular*}{0.97\textwidth}{
@{\extracolsep{\fill}}
ll*{9}{c}
@{}
}
\toprule
Dataset & Metric & \textbf{CoRE} & CAROTS & PaAno & IGAD
& GBOC & CrossAD & CATCH & MEMTO & RTdetector \\
\midrule

\multirow{4}{*}{SWaT}
& V-P
& \textbf{65.81} & \underline{63.06} & 29.56 & 44.52
& 50.06 & 48.25 & 24.17 & 30.12 & 30.92 \\
& V-R
& \textbf{86.28} & 79.32 & \underline{86.06} & 64.11
& 77.29 & 78.82 & 46.24 & 74.43 & 61.88 \\
& AUC-PR
& \underline{76.24} & \textbf{76.96} & 24.66 & 71.44
& 70.17 & 58.31 & 16.64 & 31.03 & 53.88 \\
& AUC-ROC
& \textbf{90.52} & 86.08 & \underline{88.16} & 81.70
& 82.35 & 84.64 & 34.55 & 72.73 & 80.71 \\
\midrule

\multirow{4}{*}{PSM}
& V-P
& \textbf{71.96} & \underline{67.99} & 24.47 & 60.39
& 54.59 & 56.02 & 43.66 & 45.19 & 42.04 \\
& V-R
& \textbf{84.19} & \underline{80.19} & 69.64 & 78.83
& 76.77 & 72.09 & 63.99 & 62.96 & 72.32 \\
& AUC-PR
& \underline{60.08} & \textbf{62.87} & 24.11 & 53.13
& 40.65 & 49.06 & 43.45 & 36.65 & 51.82 \\
& AUC-ROC
& \textbf{80.79} & \underline{78.00} & 70.57 & 70.60
& 71.43 & 68.10 & 65.22 & 66.43 & 75.88 \\
\midrule

\multirow{4}{*}{SMD}
& V-P
& \textbf{48.89} & 43.94 & 13.28 & \underline{47.01}
& 36.61 & 23.71 & 15.90 & 7.74 & 16.30 \\
& V-R
& \textbf{90.42} & 87.37 & 82.83 & \underline{88.12}
& 85.44 & 85.22 & 79.79 & 59.11 & 76.25 \\
& AUC-PR
& \textbf{48.53} & 45.57 & 41.46 & \underline{45.99}
& 33.78 & 18.64 & 17.21 & 6.64 & 16.17 \\
& AUC-ROC
& \underline{92.07} & 84.92 & \textbf{93.35} & 82.84
& 79.31 & 78.23 & 81.15 & 48.21 & 67.18 \\
\midrule

\multirow{4}{*}{MSL}
& V-P
& \textbf{35.02} & 28.22 & 16.60 & 25.12
& 27.15 & \underline{32.27} & 25.69 & 17.40 & 17.68 \\
& V-R
& \textbf{84.13} & 71.68 & 73.75 & 69.76
& 73.97 & \underline{80.90} & 73.51 & 56.71 & 63.59 \\
& AUC-PR
& \textbf{45.86} & 23.91 & 27.83 & 20.35
& 23.32 & \underline{28.94} & 16.78 & 13.28 & 17.42 \\
& AUC-ROC
& \underline{81.32} & 64.39 & \textbf{83.53} & 61.45
& 66.88 & 78.39 & 66.42 & 42.95 & 58.87 \\
\midrule

\multirow{4}{*}{SMAP}
& V-P
& \textbf{31.45} & \underline{28.27} & 24.68 & 26.82
& 26.04 & 15.72 & 15.54 & 16.86 & 13.62 \\
& V-R
& \textbf{69.81} & 68.55 & 65.94 & \underline{69.09}
& 66.64 & 63.57 & 54.35 & 56.04 & 52.24 \\
& AUC-PR
& \textbf{40.72} & 28.75 & \underline{32.26} & 26.30
& 26.61 & 13.36 & 13.18 & 14.86 & 18.52 \\
& AUC-ROC
& \underline{77.56} & 63.54 & \textbf{78.52} & 63.83
& 61.41 & 55.84 & 50.49 & 39.07 & 47.33 \\
\midrule

\multicolumn{2}{@{}l}{\#1 Count}
& \textbf{15} & 2 & 3 & 0 & 0 & 0 & 0 & 0 & 0 \\
\bottomrule
\end{tabular*}

\caption{
Score-based results on five datasets. V-P and V-R denote VUS-PR
and VUS-ROC, respectively. The best and second-best results are
highlighted in bold and underline.
}
\label{tab:supp-score-results}
}

\par\medskip

{
\renewcommand{\arraystretch}{1.04}

\begin{tabular*}{0.97\textwidth}{
@{\extracolsep{\fill}}
ll*{9}{c}
@{}
}
\toprule
Dataset & Metric & \textbf{CoRE} & CAROTS & PaAno & IGAD
& GBOC & CrossAD & CATCH & MEMTO & RTdetector \\
\midrule

\multirow{3}{*}{SWaT}
& Aff-F1
& \textbf{85.63} & 74.31 & 71.05 & 72.95
& 72.11 & \underline{77.53} & 75.47 & 69.51 & 69.78 \\
& Best-F1
& \textbf{85.55} & \underline{80.84} & 37.14 & 77.15
& 73.87 & 64.21 & 8.79 & 45.26 & 21.71 \\
& Range-F1
& \textbf{53.30} & \underline{51.77} & 30.81 & 30.64
& 17.99 & 16.14 & 14.83 & 13.40 & 11.69 \\
\midrule

\multirow{3}{*}{PSM}
& Aff-F1
& \textbf{88.32} & 79.99 & 71.72 & 73.68
& 72.49 & \underline{86.65} & 85.97 & 72.21 & 84.01 \\
& Best-F1
& \textbf{61.05} & \underline{59.13} & 28.16 & 50.79
& 55.03 & 49.72 & 11.71 & 43.43 & 38.41 \\
& Range-F1
& \underline{58.91} & \textbf{60.62} & 27.74 & 46.94
& 39.09 & 36.17 & 49.86 & 19.36 & 32.02 \\
\midrule

\multirow{3}{*}{SMD}
& Aff-F1
& \textbf{90.07} & 79.16 & 81.48 & 81.20
& \underline{89.48} & 85.77 & 84.78 & 76.98 & 85.37 \\
& Best-F1
& \textbf{57.66} & 55.34 & 49.28 & \underline{55.82}
& 48.73 & 24.08 & 23.75 & 14.81 & 12.94 \\
& Range-F1
& \textbf{46.60} & 31.91 & \underline{36.80} & 30.70
& 32.26 & 5.34 & 15.89 & 19.93 & 5.58 \\
\midrule

\multirow{3}{*}{MSL}
& Aff-F1
& \underline{87.88} & 82.91 & \textbf{89.14} & 82.64
& 85.82 & 78.41 & 73.96 & 83.14 & 64.91 \\
& Best-F1
& \textbf{50.34} & 41.62 & \underline{46.96} & 39.88
& 39.51 & 33.77 & 14.42 & 26.53 & 13.01 \\
& Range-F1
& \underline{42.57} & 35.27 & \textbf{44.08} & 29.03
& 27.00 & 7.32 & 18.57 & 22.13 & 7.67 \\
\midrule

\multirow{3}{*}{SMAP}
& Aff-F1
& \textbf{87.92} & 81.83 & 84.81 & 79.73
& \underline{86.41} & 77.03 & 69.96 & 80.05 & 62.49 \\
& Best-F1
& \textbf{53.43} & 38.28 & \underline{41.55} & 36.57
& 35.04 & 27.31 & 6.14 & 22.72 & 15.06 \\
& Range-F1
& \textbf{40.26} & 32.29 & \underline{39.57} & 24.60
& 30.85 & 17.06 & 17.39 & 17.05 & 10.75 \\
\midrule

\multicolumn{2}{@{}l}{\#1 Count}
& \textbf{12} & 1 & 2 & 0 & 0 & 0 & 0 & 0 & 0 \\
\bottomrule
\end{tabular*}

\caption{
Label-based results on five datasets. The best and second-best
results are highlighted in bold and underline.
}
\label{tab:supp-label-results}
}

\end{table*}

The metrics used in our experiments are divided into two
categories: score-based and label-based metrics. Let
$\mathbf y\in\{0,1\}^{T}$ and $\mathbf s\in\mathbb R^{T}$
denote the ground-truth labels and anomaly scores, respectively.
Given a threshold $\theta$, we obtain binary predictions
$\widehat y_t^\theta=\mathbb I(s_t\geq\theta)$ and compute
precision $P(\theta)$, recall $R(\theta)$, true-positive rate
$\operatorname{TPR}(\theta)$, and false-positive rate
$\operatorname{FPR}(\theta)$. We use
\begin{equation}
F_1(P,R)=\frac{2PR}{P+R}
\label{eq:metric_f1}
\end{equation}
to denote the harmonic mean of a precision--recall pair.

\paragraph{Score-based Metrics.}

Score-based metrics directly evaluate continuous anomaly scores
over multiple thresholds. Given curve points indexed in increasing
recall or false-positive rate, AUC-PR~\cite{davis2006relationship}
and AUC-ROC~\cite{fawcett2006introduction} are computed as
\begin{equation}
\begin{aligned}
\operatorname{AUC\text{-}PR}
&=
\frac{1}{2}\sum_{k=1}^{K}
\bigl(P_{k-1}+P_k\bigr)
\bigl(R_k-R_{k-1}\bigr),\\
\operatorname{AUC\text{-}ROC}
&=
\frac{1}{2}\sum_{k=1}^{K}
\bigl(\operatorname{TPR}_{k-1}+\operatorname{TPR}_k\bigr)
\bigl(\operatorname{FPR}_k-\operatorname{FPR}_{k-1}\bigr).
\end{aligned}
\label{eq:auc_metrics}
\end{equation}

VUS-PR and VUS-ROC~\cite{paparrizos2022volume} further evaluate
performance over both detection thresholds and temporal tolerance
ranges. Let $\mathcal L$ be the set of considered buffer lengths,
and let $\operatorname{R\text{-}AUC\text{-}PR}(\ell)$ and
$\operatorname{R\text{-}AUC\text{-}ROC}(\ell)$ denote the
range-aware AUC values under buffer length $\ell$. Then,
\begin{equation}
\begin{aligned}
\operatorname{VUS\text{-}PR}
&=
\frac{1}{|\mathcal L|}
\sum_{\ell\in\mathcal L}
\operatorname{R\text{-}AUC\text{-}PR}(\ell),\\
\operatorname{VUS\text{-}ROC}
&=
\frac{1}{|\mathcal L|}
\sum_{\ell\in\mathcal L}
\operatorname{R\text{-}AUC\text{-}ROC}(\ell).
\end{aligned}
\label{eq:vus_metrics}
\end{equation}
The VUS metrics therefore reduce dependence on any single
detection threshold or temporal tolerance.

\paragraph{Label-based Metrics.}
Label-based metrics evaluate binary predictions produced at a
specific threshold. Best-F1 reports the maximum point-wise F1
over all candidate thresholds:
\begin{equation}
\operatorname{Best\text{-}F1}
=
\max_{\theta}
F_1\bigl(P(\theta),R(\theta)\bigr).
\label{eq:best_f1}
\end{equation}

Range-F1~\cite{tatbul2018precision} evaluates predicted and
ground-truth anomaly ranges. Let
$\mathcal R=\{R_i\}_{i=1}^{N_r}$ and
$\mathcal P_\theta=\{P_j^\theta\}_{j=1}^{N_p}$ denote their
respective range sets. Range recall and precision are defined as
\begin{equation}
\begin{aligned}
\operatorname{R\text{-}R}(\theta)
&=
\frac{1}{N_r}
\sum_{i=1}^{N_r}
\left[
\alpha\,\operatorname{ER}(R_i,\mathcal P_\theta)
+
(1-\alpha)\operatorname{OR}(R_i,\mathcal P_\theta)
\right],\\
\operatorname{R\text{-}P}(\theta)
&=
\frac{1}{N_p}
\sum_{j=1}^{N_p}
\operatorname{OR}(P_j^\theta,\mathcal R),
\end{aligned}
\label{eq:range_pr}
\end{equation}
where $\operatorname{ER}$ rewards the existence of an overlap and
$\operatorname{OR}$ measures overlap quality while accounting for
its size, position, and cardinality. Range-F1 is then
\begin{equation}
\operatorname{Range\text{-}F1}
=
\max_{\theta}
F_1\left(
\operatorname{R\text{-}P}(\theta),
\operatorname{R\text{-}R}(\theta)
\right).
\label{eq:range_f1}
\end{equation}

Affiliation-based evaluation~\cite{huet2022local} partitions the
timeline into affiliation zones associated with individual
ground-truth events. Let $P_j^{\mathrm{aff}}(\theta)$ and
$R_j^{\mathrm{aff}}(\theta)$ denote the affiliation precision and
recall probabilities of the $j$-th event, obtained by comparing
its directed temporal distances with random predictions in the
same affiliation zone. The global scores are
\begin{equation}
\begin{aligned}
\operatorname{Aff\text{-}P}(\theta)
&=
\frac{1}{|\mathcal J_\theta|}
\sum_{j\in\mathcal J_\theta}
P_j^{\mathrm{aff}}(\theta),\\
\operatorname{Aff\text{-}R}(\theta)
&=
\frac{1}{N_r}
\sum_{j=1}^{N_r}
R_j^{\mathrm{aff}}(\theta),
\end{aligned}
\label{eq:affiliation_pr}
\end{equation}
where $\mathcal J_\theta$ contains affiliation zones with at least
one prediction. The reported Aff-F1 is
\begin{equation}
\operatorname{Aff\text{-}F1}
=
\max_{\theta}
F_1\left(
\operatorname{Aff\text{-}P}(\theta),
\operatorname{Aff\text{-}R}(\theta)
\right).
\label{eq:affiliation_f1}
\end{equation}

All metrics are calculated from point-level anomaly scores
without point adjustment, and higher values indicate better
detection performance.

\subsection{Implementation Details}
\label{app:implementation_details}

All experiments are implemented in PyTorch 2.9.0 and conducted
on a single NVIDIA RTX 5070 Ti GPU. Unless otherwise specified,
CoRE uses the same hyperparameter configuration across datasets.
We set the response length to $L=64$ and construct each context
from $H=4$ historical windows with a sampling stride of
$\delta=32$, resulting in a total temporal span of 192 time steps.
All representation dimensions are set to 64.

The response and context encoders are sequentially pretrained
for 8 epochs each using AdamW with a learning rate of $10^{-3}$
and a batch size of 512, and are subsequently frozen.
State-level compatibility learning and evolution-guided
refinement are then performed for 20 epochs each, with
learning rates of $10^{-3}$ and $10^{-4}$, respectively,
using a batch size of 256. We use a weight decay of $10^{-4}$
and gradient clipping of 1.0.

To assess performance stability, we repeat training and
evaluation with five random seeds and report the corresponding
means and standard deviations in Section~\ref{app:seed_stability}.
The key hyperparameters of CoRE are summarized in
Table~\ref{tab:core_hyperparameters}.
Additional sensitivity analyses are provided in
Section~\ref{app:additional_sensitivity}.

\subsection{Integration with Existing Detectors}
\label{app:retrieval_integration}

To investigate the generalizability of context-compatible
retrieval, we incorporate the proposed retrieval mechanism
into three representative anomaly detectors: PaAno, GBOC,
and CrossAD.

\paragraph{PaAno and GBOC.}
Both methods detect anomalies by measuring deviations from
normal references or prototypes. Instead of matching test
responses against the global reference set, we restrict
their matching scope to context-compatible references
retrieved according to the current context.

\paragraph{CrossAD.}
Although CrossAD is a reconstruction-based method, its
Global Multi-scale Context module uses global prototypes
to guide reconstruction. We replace these global prototypes
with context-compatible references, allowing reconstruction
to be guided by normal patterns relevant to the current context.

These integrations investigate whether context-conditioned
reference selection can benefit different anomaly detection
paradigms, including reference-based and reconstruction-based
methods.

\section{Additional Experiment Results}

\subsection{Additional Main Results}

Due to space constraints in the main paper, we provide more comprehensive
experimental results in this section. Specifically, we report score-based
metrics, including VUS-PR, VUS-ROC, AUC-PR, and AUC-ROC, as well as
label-based metrics, including Aff-F1, Best-F1, and Range-F1. These two
groups of metrics provide complementary evaluations of threshold-independent
anomaly ranking and threshold-dependent detection performance.

As shown in Tables~\ref{tab:supp-score-results}
and~\ref{tab:supp-label-results}, CoRE ranks first in 15 out of
20 score-based comparisons and 12 out of 15 label-based comparisons,
while ranking second in all remaining cases. In particular, CoRE
achieves the best VUS-PR and VUS-ROC results across all five datasets,
demonstrating consistent performance under different temporal
tolerance ranges. Its competitive AUC-PR and AUC-ROC results further
show that the improvement is preserved under standard
threshold-independent ranking criteria. CoRE also performs robustly
on Aff-F1, Best-F1, and Range-F1, obtaining the best result in 12 of
15 settings under different thresholding and event-aware evaluation
protocols. Overall, CoRE ranks first or second across all 35
dataset-metric combinations among the evaluated methods,
demonstrating consistent performance under diverse
evaluation protocols.

\subsection{Additional Baseline Comparisons}
\label{app:additional_baselines}

\begin{table*}[t]
\centering
\small
\begin{tabular*}{0.85\textwidth}{
@{\extracolsep{\fill}}llcccc@{}
}
\toprule
Dataset & Metric & CoRE & MTAD-GAT & GDN & TSPulse-FT \\
\midrule
\multirow{3}{*}{SWaT}
& V-P    & \textbf{65.81} & 47.48 & 26.91 & 17.50 \\
& V-R    & \textbf{86.28} & 71.21 & 47.89 & 48.10 \\
& Aff-F1 & \textbf{85.63} & 72.64 & 74.04 & 69.14 \\
\midrule
\multirow{3}{*}{PSM}
& V-P    & \textbf{71.96} & 61.96 & 56.45 & 16.62 \\
& V-R    & \textbf{84.19} & 71.04 & 65.12 & 62.59 \\
& Aff-F1 & \textbf{88.32} & 74.72 & 68.83 & 55.12 \\
\bottomrule
\end{tabular*}
\caption{Comparison with additionalComparison with additional baselines (\%).
V-P and V-R denote VUS-PR and VUS-ROC, respectively.
Dashes indicate unreported results.}
\label{tab:additional_baselines}
\end{table*}

We further compare CoRE with two representative
forecasting-based methods, MTAD-GAT and GDN, and a
time series foundation model-based method, TSPulse-FT.

As shown in Table~\ref{tab:additional_baselines}, CoRE
consistently outperforms these methods across all three
metrics on SWaT and PSM. Compared with forecasting-based
methods that assess anomalies through prediction errors,
CoRE evaluates responses against multiple compatible
normal references, accommodating diverse normal patterns
under a given context.

The comparison with TSPulse-FT further suggests that
strong general-purpose time series modeling capabilities
do not necessarily translate into effective anomaly
discrimination. These results highlight the benefit of
explicitly modeling context-response compatibility
for anomaly detection.

\begin{figure*}[t]
\centering

\makebox[\textwidth][c]{%
\sensitivitypanel
{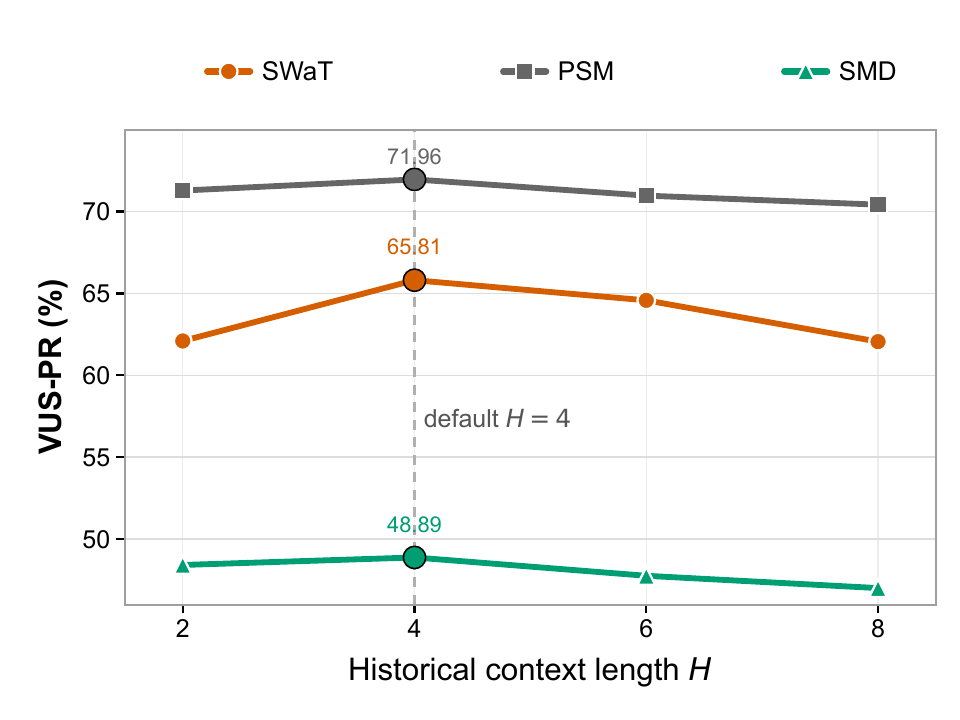}
{\textbf{(a)} Historical Context Length $H$}
\hfill
\sensitivitypanel
{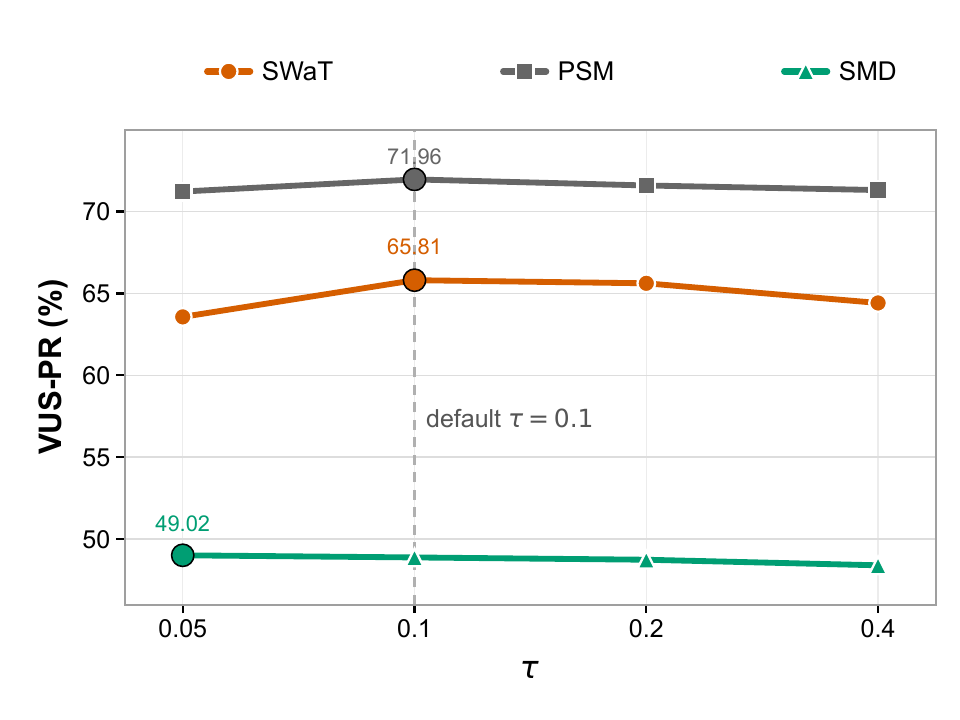}
{\textbf{(b)} Anchor Temperature $\tau$}
}

\par\medskip

\makebox[\textwidth][c]{%
\sensitivitypanel
{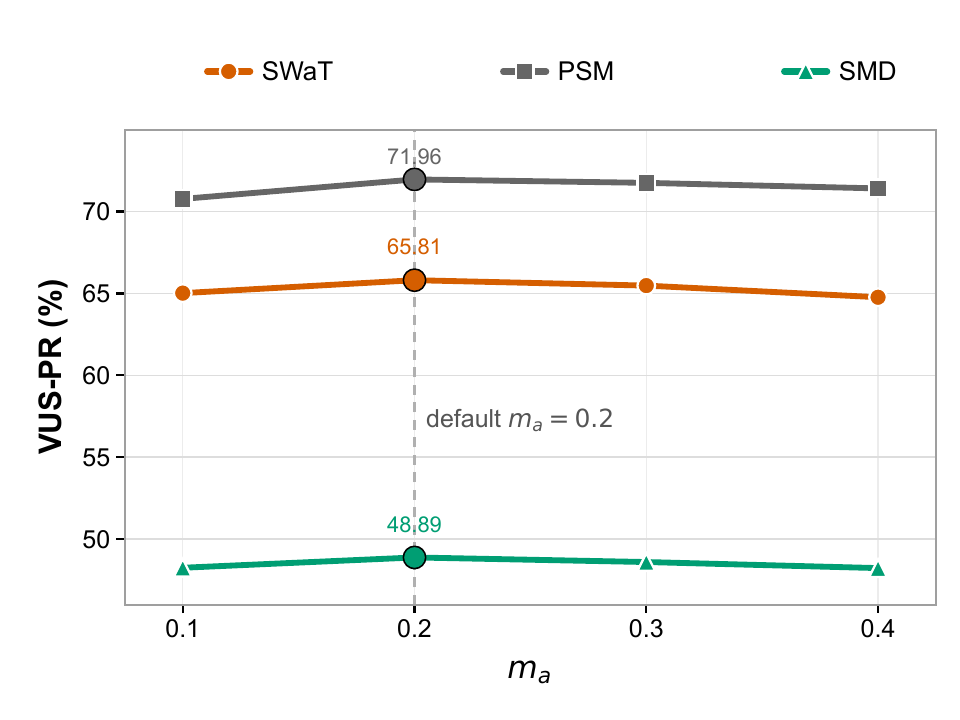}
{\textbf{(c)} Preservation Margin $m_a$}
\hfill
\sensitivitypanel
{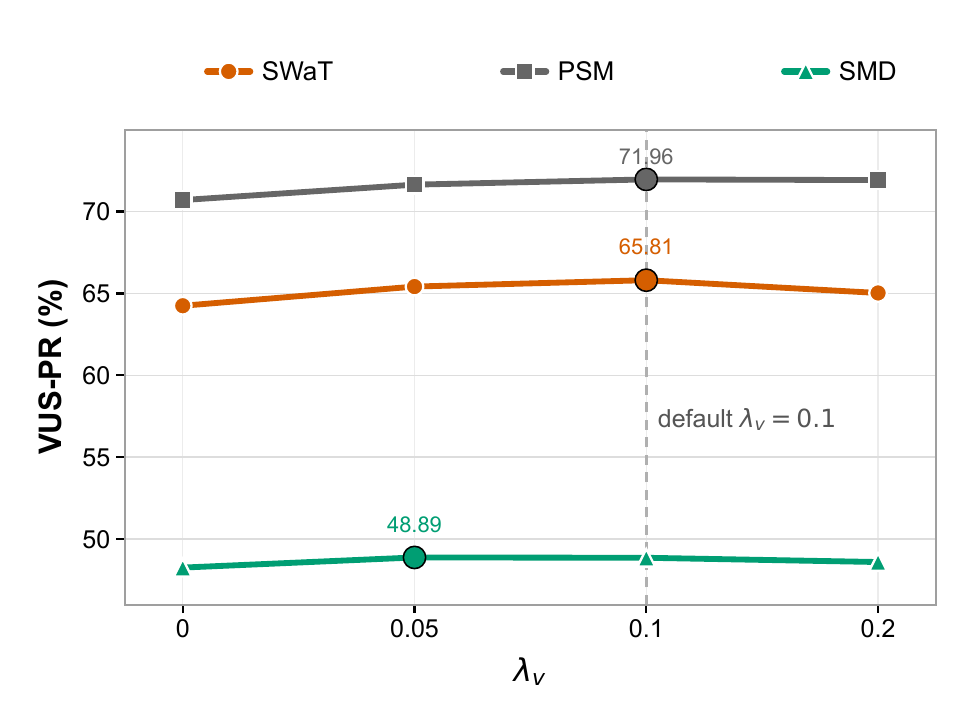}
{\textbf{(d)} Variance Weight $\lambda_v$}
}

\caption{
Sensitivity analysis of CoRE with respect to the historical context
length $H$, anchor temperature $\tau$, preservation margin $m_a$,
and variance-regularization weight $\lambda_v$.
}
\label{fig:additional_sensitivity}
\end{figure*}
\begin{table}[t]
\centering
\small
\renewcommand{\arraystretch}{1.08}
\begin{tabular*}{\columnwidth}{
@{\extracolsep{\fill}}
lccc
@{}
}
\toprule
$(K_s^{\pm},K_e^{\pm})$
& SWaT
& PSM
& SMD \\
\midrule
$(16,8)$
& 63.24
& 68.08
& 48.09 \\

$(32,16)$
& 64.16
& 70.61
& \underline{48.34} \\

$\mathbf{(48,24)}$
& \underline{65.81}
& \underline{71.96}
& \textbf{48.89} \\

$(64,32)$
& \textbf{65.85}
& 71.90
& 47.97 \\

$(96,48)$
& 65.51
& \textbf{72.13}
& 47.02 \\
\bottomrule
\end{tabular*}
\caption{
Sensitivity of VUS-PR (\%) to the state- and evolution-level
neighborhood sizes. The default setting is highlighted in bold.
The best and second-best results in each column are marked in
bold and underline, respectively.
}
\label{tab:neighborhood_sensitivity}
\end{table}

\subsection{Additional Sensitivity Analysis}
\label{app:additional_sensitivity}

We further examine the sensitivity of CoRE to the input
configuration $(L,H,\delta)$, shared anchor temperature
$\tau$ with $\tau_s=\tau_e=\tau$, preservation margin $m_a$,
variance-regularization weight $\lambda_v$, and state- and
evolution-level neighborhood sizes $(K_s^{\pm},K_e^{\pm})$.
We vary one setting at a time while keeping
all others fixed and report VUS-PR on SWaT, PSM, and SMD.

As shown in Fig.~\ref{fig:additional_sensitivity}, CoRE remains stable
over broad parameter ranges. The context length $H=4$ consistently
performs best, suggesting that shorter contexts provide insufficient
historical information, whereas longer ones may introduce redundant
patterns. The anchor temperature has a relatively limited effect:
$\tau=0.1$ achieves the best results on SWaT and PSM and remains close
to the optimum on SMD. Similarly, $m_a=0.2$ consistently yields the
strongest performance by balancing the preservation of coarse
state-level regions with sufficient flexibility for evolution-guided
refinement. Setting $\lambda_v=0$ degrades performance across all
three datasets, confirming the benefit of variance regularization.
Moderate weights provide stable improvements, while larger values
offer little additional benefit and may slightly interfere with the
learned compatibility structure.

Table~\ref{tab:neighborhood_sensitivity} further analyzes the
neighborhood scale. We set
$K_s^+=K_s^-=K_s$ and $K_e^+=K_e^-=K_e$. Since evolution
refinement re-mines $K_e$ evolution-similar and $K_e$
evolution-dissimilar contexts from the $K_s$ state-compatible
candidates, we use $K_s=2K_e$ to evenly allocate the coarse
candidate region to the two refined subsets. This coupled setting
also avoids independently tuning four neighborhood sizes. Very small
neighborhoods provide insufficient coverage of local compatibility
patterns, whereas overly large ones may include less relevant
contexts, particularly on SMD. The default setting
$(K_s,K_e)=(48,24)$ achieves the best result on SMD and remains
within $0.04$ and $0.17$ percentage points of the best results on
SWaT and PSM, respectively. Overall, it provides consistently strong
or near-optimal performance across datasets without dataset-specific
tuning.

\begin{table}[t]
\centering
\small
\setlength{\tabcolsep}{3pt}
\begin{tabular*}{\columnwidth}{
@{\extracolsep{\fill}}lcccc@{}
}
\toprule
& Value & SWaT & PSM & SMD \\
\midrule
\multirow{3}{*}{$L$}
& 32  & 62.07 & 70.16 & 47.65 \\
& 64  & \textbf{65.81} & 71.96 & \textbf{48.89} \\
& 128 & 65.42 & \textbf{72.05} & 48.56 \\
\midrule
\multirow{3}{*}{$\delta$}
& 1  & 64.17 & 69.34 & 46.47 \\
& 32 & \textbf{65.81} & 71.96 & \textbf{48.89} \\
& 64 & 65.75 & \textbf{72.02} & 48.80 \\
\bottomrule
\end{tabular*}
\caption{Sensitivity to window length $L$ and context stride $\delta$ (VUS-PR).}
\label{tab:window_sensitivity}
\end{table}

\paragraph{Response Window Length.}
We examine the effect of the response window length
$L\in\{32,64,128\}$. As shown in
Table~\ref{tab:window_sensitivity}, $L=32$ consistently
underperforms the default setting, suggesting that shorter
windows may provide insufficient information for response
representation. Increasing $L$ to 128 yields only limited
improvements on PSM and slightly degrades performance on
SWaT and SMD. Thus, $L=64$ provides a favorable balance
across datasets.

\paragraph{Context Stride and Window Overlap.}
With $L=64$, we evaluate three context strides
$\delta\in\{1,32,64\}$, corresponding to highly overlapping,
partially overlapping, and non-overlapping windows,
respectively. Each configuration is evaluated over five
random seeds.

As shown in Table~\ref{tab:window_sensitivity},
$\delta=1$ consistently yields lower mean VUS-PR.
The non-overlapping setting ($\delta=64$) achieves
comparable mean performance to $\delta=32$, with
differences within 0.09 percentage points, but exhibits
larger standard deviations across all three datasets.
We therefore adopt $\delta=L/2$ as the default setting
for its favorable balance between detection performance
and stability.

Since varying $\delta$ also changes the total temporal
span of each context-response pair, these results reflect
the combined effects of window overlap and historical
coverage.

\subsection{Comparison with Longer Input Windows}
\label{app:long_input_comparison}
\begin{table}[t]
\centering
\small
\setlength{\tabcolsep}{3pt}
\begin{tabular*}{\columnwidth}{
@{\extracolsep{\fill}}lccc@{}
}
\toprule
Method & Input span & SWaT & PSM \\
\midrule
\multirow{2}{*}{CAROTS}
& 64  & 63.06 & 67.99 \\
& 320 & 55.94 & 60.57 \\
\midrule
\multirow{2}{*}{PaAno}
& 64  & 29.56 & 24.47 \\
& 320 & 36.49 & 31.90 \\
\midrule
\multirow{2}{*}{GBOC}
& 64  & 50.06 & 54.59 \\
& 320 & 35.21 & 48.67 \\
\midrule
\textbf{CoRE}
& 192 & \textbf{65.81} & \textbf{71.96} \\
\bottomrule
\end{tabular*}
\caption{Performance comparison under different input spans (VUS-PR).}
\label{tab:long_input_comparison}
\end{table}

CoRE incorporates historical information through multiple
context windows, covering $L+H\delta=192$ time steps under
the default configuration. To investigate whether simply
increasing the input window length can achieve comparable
performance, we extend the input windows of CAROTS, PaAno,
and GBOC from 64 to 320 time steps.

As shown in Table~\ref{tab:long_input_comparison},
longer inputs improve PaAno but degrade the performance
of CAROTS and GBOC. Despite using a shorter temporal span
than these extended-input variants, CoRE consistently
achieves better performance on both datasets. These results
suggest that increasing temporal coverage alone cannot
reproduce the benefits of context-compatible retrieval.

\subsection{Context-Mismatch Evaluation}
\label{app:controlled_mismatch}

\begin{table*}[t]
\centering
\small
\setlength{\tabcolsep}{3pt}
\begin{tabular*}{\textwidth}{
@{\extracolsep{\fill}}llccccc@{}
}
\toprule
Synthetic Set & Metric & CoRE & CAROTS & PaAno & CrossAD & GBOC \\
\midrule
\multirow{3}{*}{Shape}
& AUC-ROC & 75.07 & \textbf{87.81} & \underline{79.10} & 62.07 & 51.04 \\
& AUC-PR  & \underline{67.44} & \textbf{72.18} & 48.39 & 55.53 & 50.20 \\
& PairACC & \underline{93.41} & \textbf{95.82} & 53.76 & 60.27 & 53.98 \\
\midrule
\multirow{3}{*}{State}
& AUC-ROC & \textbf{98.37} & \underline{74.93} & 41.70 & 27.49 & 16.97 \\
& AUC-PR  & \textbf{98.15} & \underline{70.74} & 42.01 & 37.30 & 11.50 \\
& PairACC & \textbf{96.36} & \underline{72.73} & 30.45 & 26.82 & 12.55 \\
\midrule
\multirow{3}{*}{Evolution}
& AUC-ROC & \textbf{97.97} & \underline{67.40} & 41.99 & 40.39 & 17.67 \\
& AUC-PR  & \textbf{97.68} & \underline{60.35} & 32.84 & 31.95 & 11.77 \\
& PairACC & \textbf{95.02} & \underline{68.62} & 31.34 & 33.83 & 10.47 \\
\bottomrule
\end{tabular*}
\caption{Detection performance on controlled synthetic test sets
constructed from SWaT (\%).
The best and second-best results are highlighted in bold
and underline, respectively.}
\label{tab:controlled_mismatch}
\end{table*}
\begin{table}[t]
\centering
\small
\setlength{\tabcolsep}{3pt}
\begin{tabular*}{\columnwidth}{
@{\extracolsep{\fill}}lcc@{}
}
\toprule
Strategy & State Mismatch & Evolution Mismatch \\
\midrule
Global         & 44.01 & 39.54 \\
State only     & \textbf{98.53} & 80.22 \\
Joint learning & 93.98 & \underline{93.61} \\
\midrule
CoRE           & \underline{98.15} & \textbf{97.68} \\
\bottomrule
\end{tabular*}
\caption{Discrimination of state and evolution mismatches
under different compatibility learning strategies (AUC-PR).}
\label{tab:mismatch_ablation}
\end{table}

\paragraph{Synthetic Test Construction.}
To investigate whether CoRE can identify context-dependent
anomalies rather than merely abnormal response shapes, we
construct three paired synthetic test sets from normal SWaT
data:

\begin{itemize}
    \item \textbf{Shape.} We inject spike, drift, or
    oscillation patterns into normal responses to evaluate
    the ability to detect response-level anomalies.

    \item \textbf{State.} We replace the original normal
    response with a normal response associated with a
    distinctly different operating state, creating
    state-dependent contextual mismatches.

    \item \textbf{Evolution.} We replace the original normal
    response with a normal response associated with a
    similar operating state but an incompatible evolution
    trend, creating evolution-dependent contextual mismatches.
\end{itemize}

Unlike Shape anomalies, the synthetic responses in State
and Evolution retain their original normal response patterns
but are incompatible with the given context. Target contexts
are sampled from normal test segments, while donor responses
are drawn from normal training data. Each synthetic response
is paired with the original normal response under the same
context, enabling controlled evaluation of context-response
incompatibility.

\paragraph{Evaluation Metrics.}
We report AUC-ROC, AUC-PR, and paired accuracy (PairACC).
While AUC-ROC and AUC-PR evaluate overall anomaly
discrimination, PairACC measures whether a detector assigns
a higher anomaly score to an incompatible or distorted
response than to its paired normal response. For $N$ paired
samples, PairACC is defined as
\begin{equation}
\mathrm{PairACC}
=
\frac{1}{N}
\sum_{i=1}^{N}
\mathbb{I}
\left[
s\!\left(C_i,R_i^{\mathrm{syn}}\right)
>
s\!\left(C_i,R_i^{\mathrm{nor}}\right)
\right],
\label{eq:pairacc}
\end{equation}
where $\mathbb{I}[\cdot]$ denotes the indicator function,
and $R_i^{\mathrm{syn}}$ and $R_i^{\mathrm{nor}}$ denote the
synthetic and original normal responses under the same
context $C_i$, respectively.

\paragraph{Context-Mismatch Detection Performance.}
As shown in Table~\ref{tab:controlled_mismatch}, CoRE
achieves competitive performance on Shape anomalies but
underperforms CAROTS across all three metrics, indicating
that its advantages do not arise from universally stronger
response-shape discrimination.

In contrast, CoRE substantially outperforms the evaluated
baselines on both context-mismatch sets. It achieves
AUC-PR values of $98.15\%$ and $97.68\%$ on State and
Evolution mismatches, exceeding the strongest baseline
by 27.41 and 37.33 percentage points, respectively.
The corresponding PairACC values of $96.36\%$ and
$95.02\%$ further demonstrate its ability to distinguish
context-incompatible responses from their paired normal
responses.

The contrasting performance across the three synthetic
sets supports our motivation that context-compatible
retrieval is particularly beneficial for detecting
globally normal yet context-incompatible responses.

\paragraph{State and Evolution Discrimination.}
While the ablation study in the main paper evaluates
overall detection performance, we further investigate
whether incorporating evolution information compromises
state-level discrimination.

As shown in Table~\ref{tab:mismatch_ablation}, State-only
retrieval effectively identifies state mismatches but
struggles with evolution mismatches. Incorporating both
cues through direct joint learning improves evolution
discrimination from $80.22\%$ to $93.61\%$, but reduces
state discrimination from $98.53\%$ to $93.98\%$.

In contrast, CoRE further improves evolution discrimination
to $97.68\%$ while retaining state discrimination at
$98.15\%$. These results reveal the advantage of separating
state-level organization from evolution-guided refinement:
CoRE incorporates evolution information without substantially
compromising its ability to distinguish incompatible states.

\subsection{Qualitative Analysis of Context-Compatible Retrieval}
\label{app:qualitative_retrieval}

\begin{figure*}[t]
\centering
\renewcommand{\arraystretch}{1.0}

\begin{tabular}{
@{}
M{7mm}
@{\hspace{3.5mm}}
c
@{\hspace{3.5mm}}
c
@{\hspace{3.5mm}}
c
@{}
}
&
\textbf{Retrieval-revealed Anomaly}
&
\textbf{Globally Detectable Anomaly}
&
\textbf{Normal}
\\[2mm]

\rotatebox[origin=c]{90}{\textbf{SWaT}}
&
\casepanel{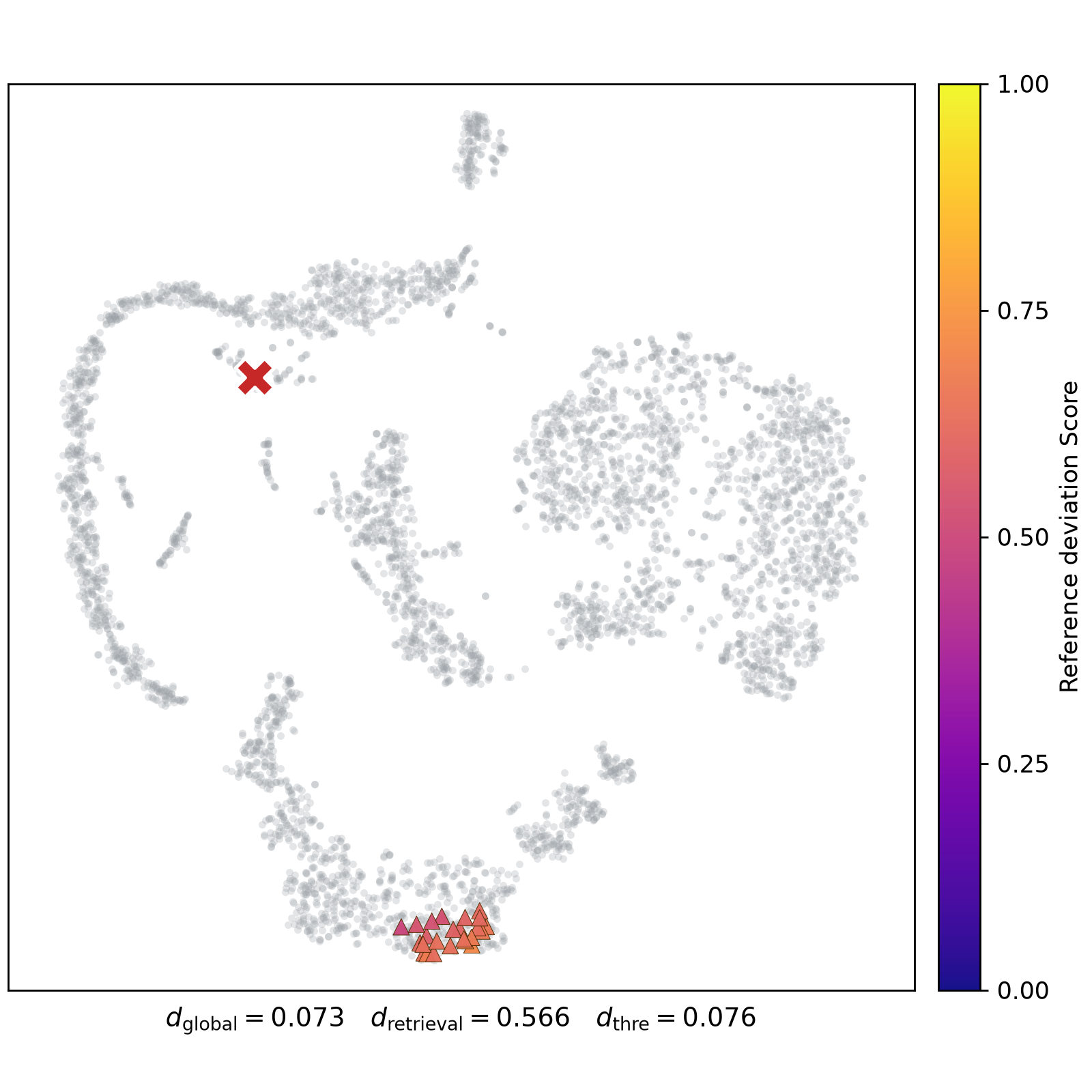}
&
\casepanel{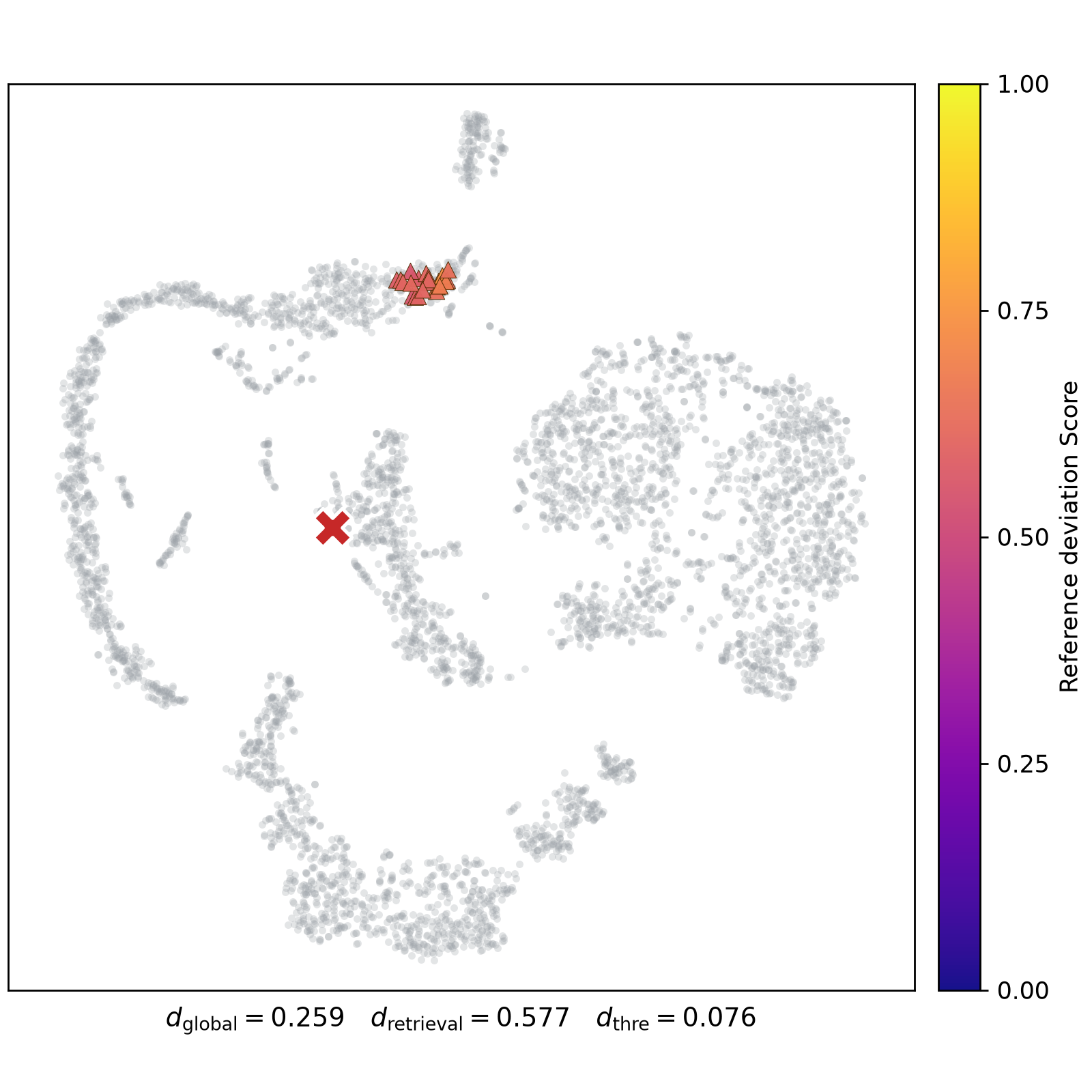}
&
\casepanel{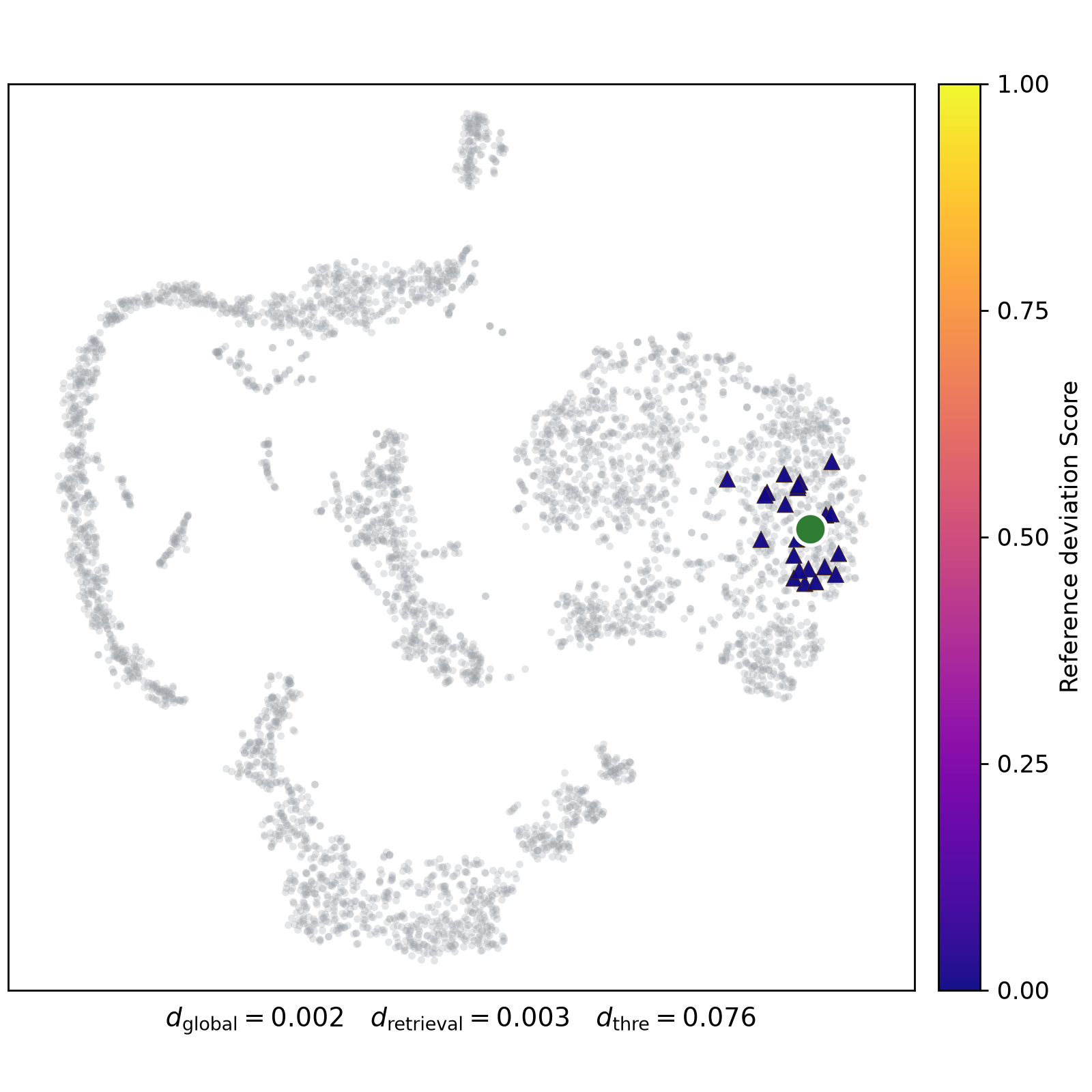}
\\[3.5mm]

\rotatebox[origin=c]{90}{\textbf{PSM}}
&
\casepanel{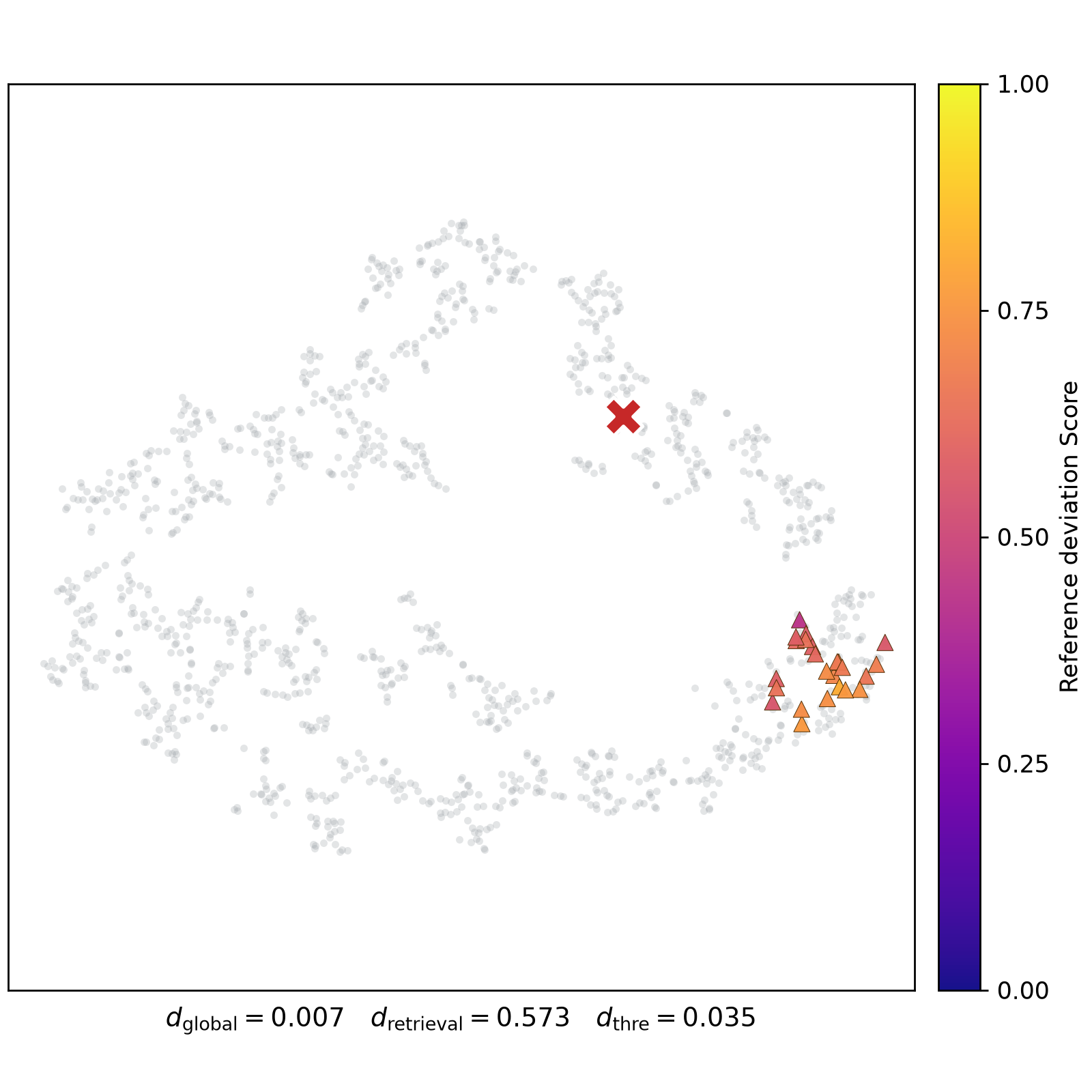}
&
\casepanel{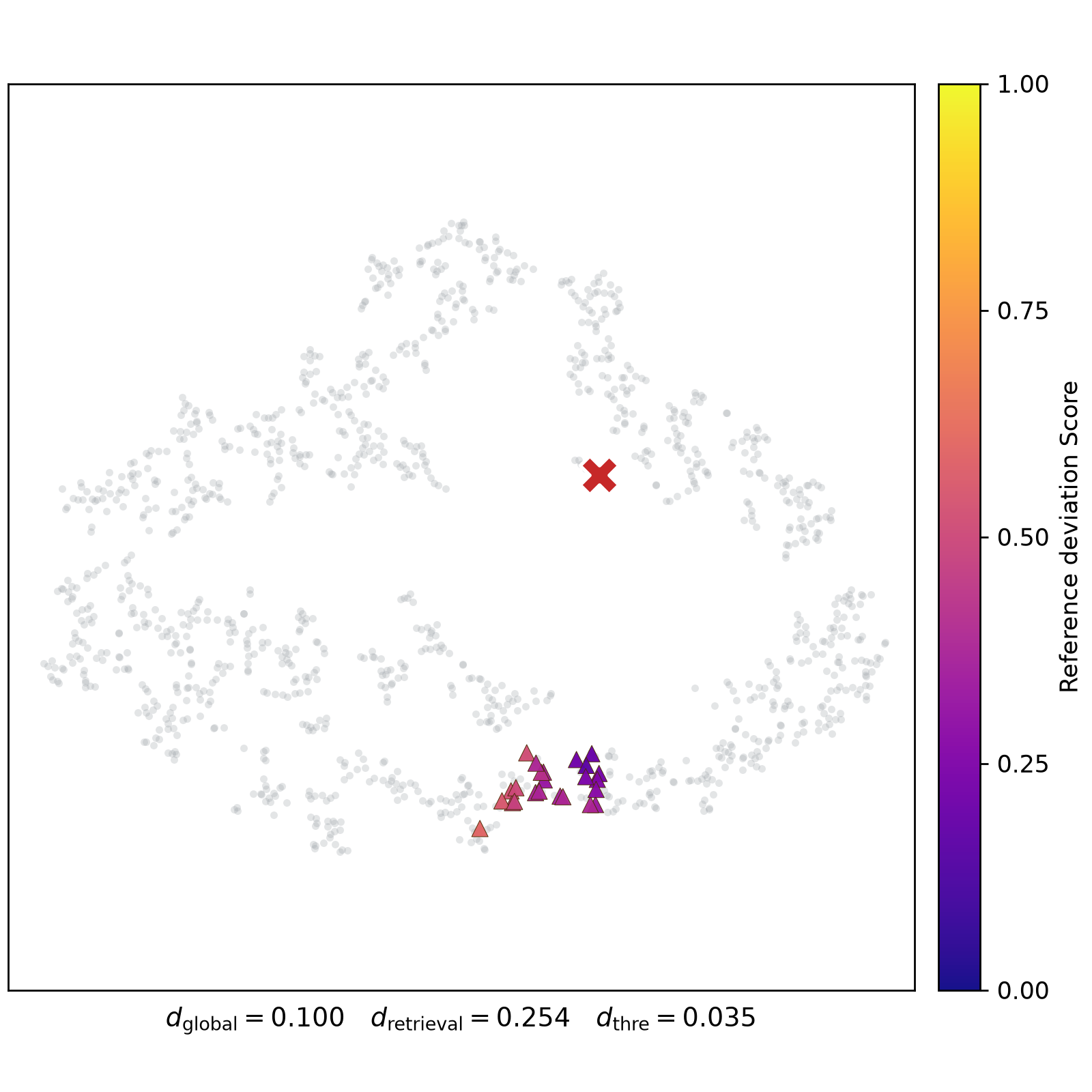}
&
\casepanel{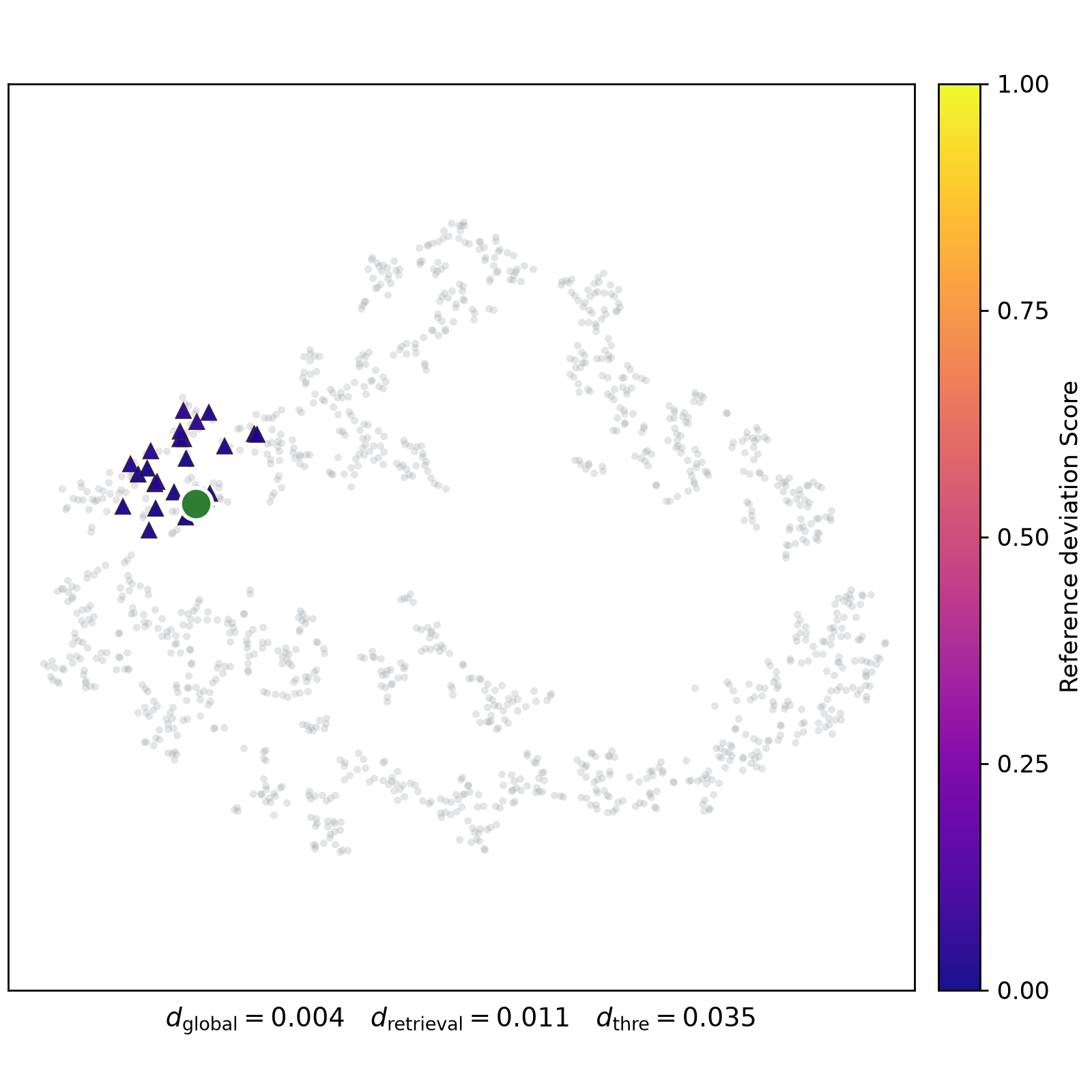}
\\[3.5mm]

\rotatebox[origin=c]{90}{\textbf{SMD}}
&
\casepanel{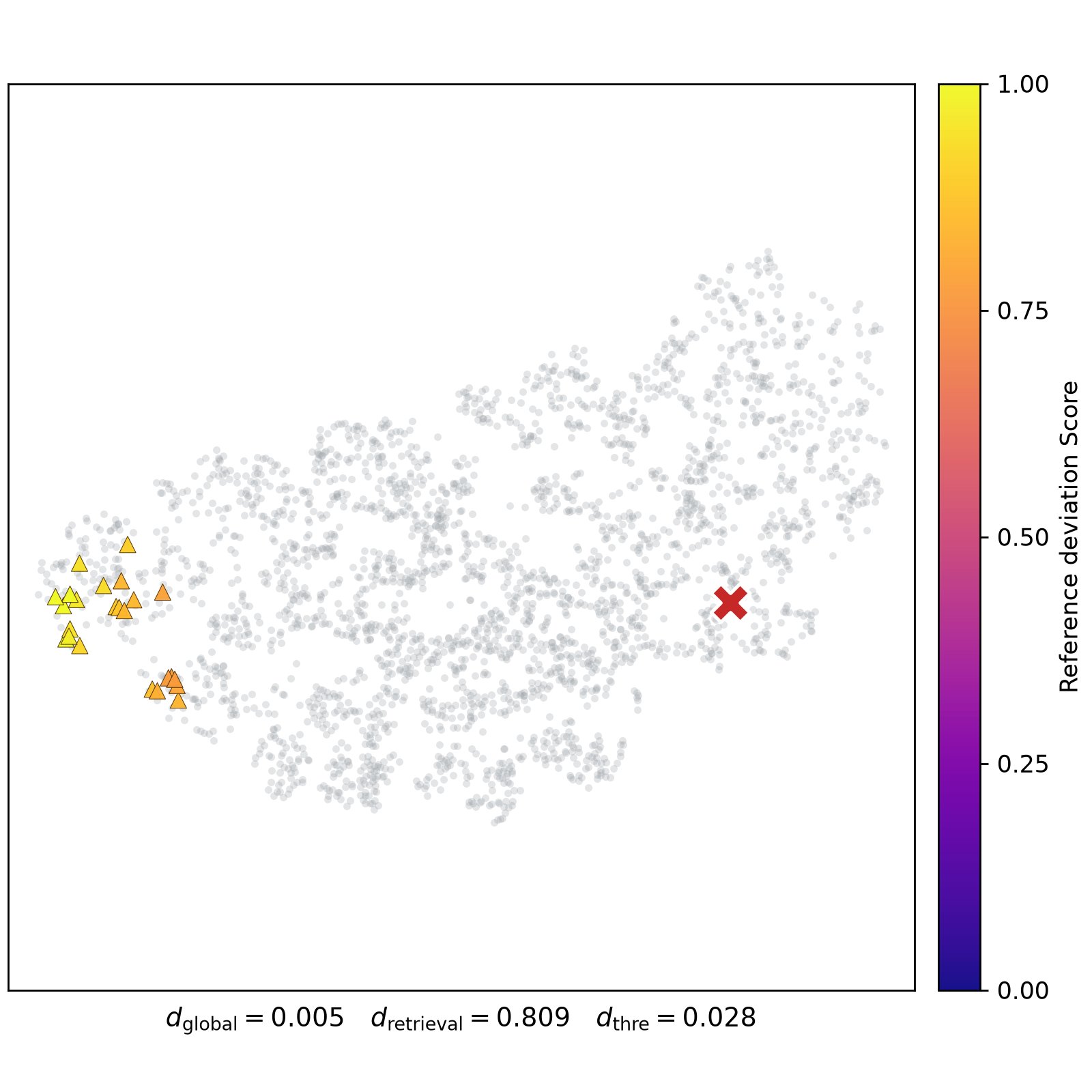}
&
\casepanel{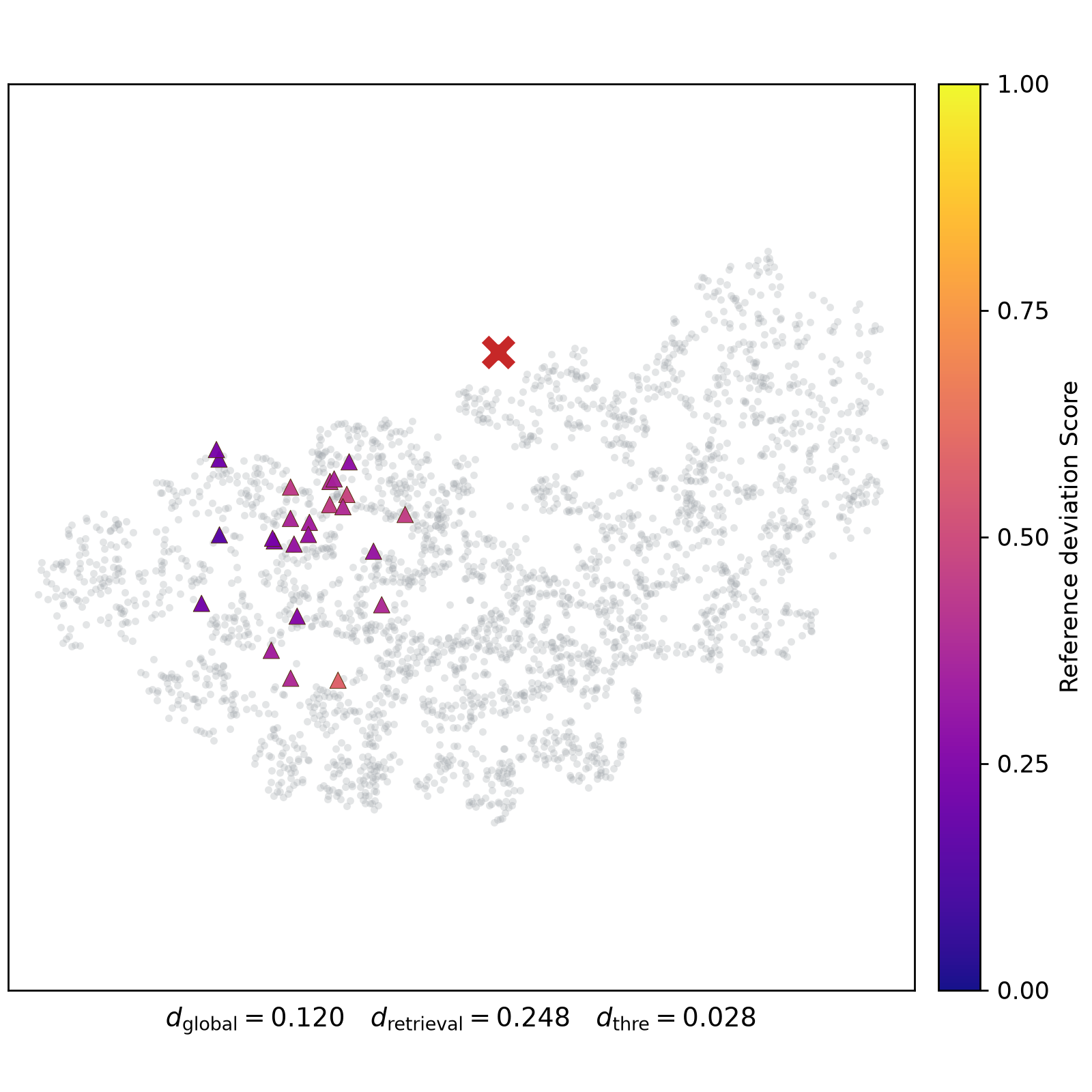}
&
\casepanel{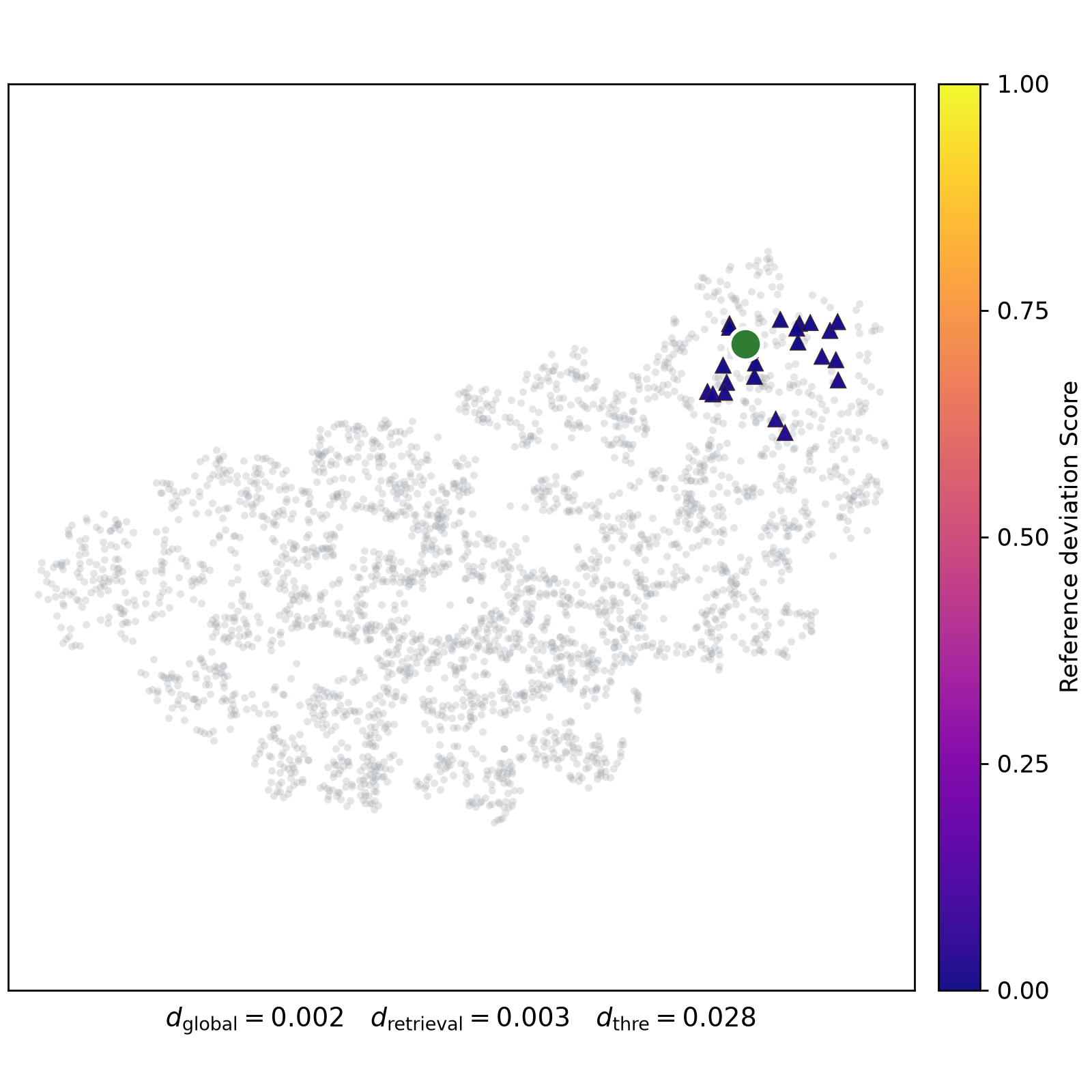}
\\
\end{tabular}

\caption{
Qualitative examples of context-compatible reference retrieval on
SWaT, PSM, and SMD. Each row corresponds to one dataset, while the
columns show a retrieval-revealed anomaly, a globally detectable
anomaly, and a normal sample, respectively. Gray dots denote the
global normal response memory, colored triangles the retrieved
context-compatible references, green circles normal responses, and
red crosses anomalous responses. Retrieval-revealed anomalies remain
close to some global references but deviate substantially from their
compatible references. Here, $d_g$ and $d_r$ denote the deviations
from the global and retrieved references, respectively. Retrieval and
distance computation are performed in the original representation
space, and the two-dimensional projections are used only for
visualization.
}

\label{fig:qualitative_retrieval_part1}
\end{figure*}

\begin{figure*}[t]
\centering

\begin{tabular}{
@{}
c
@{\hspace{4mm}}
c
@{\hspace{4mm}}
c
@{\hspace{4mm}}
c
@{}
}
&
\textbf{Retrieval-Revealed Anomaly}
&
\textbf{Globally Detectable Anomaly}
&
\textbf{Normal}
\\[2.5mm]

\datasetname{MSL}
&
\casepanel{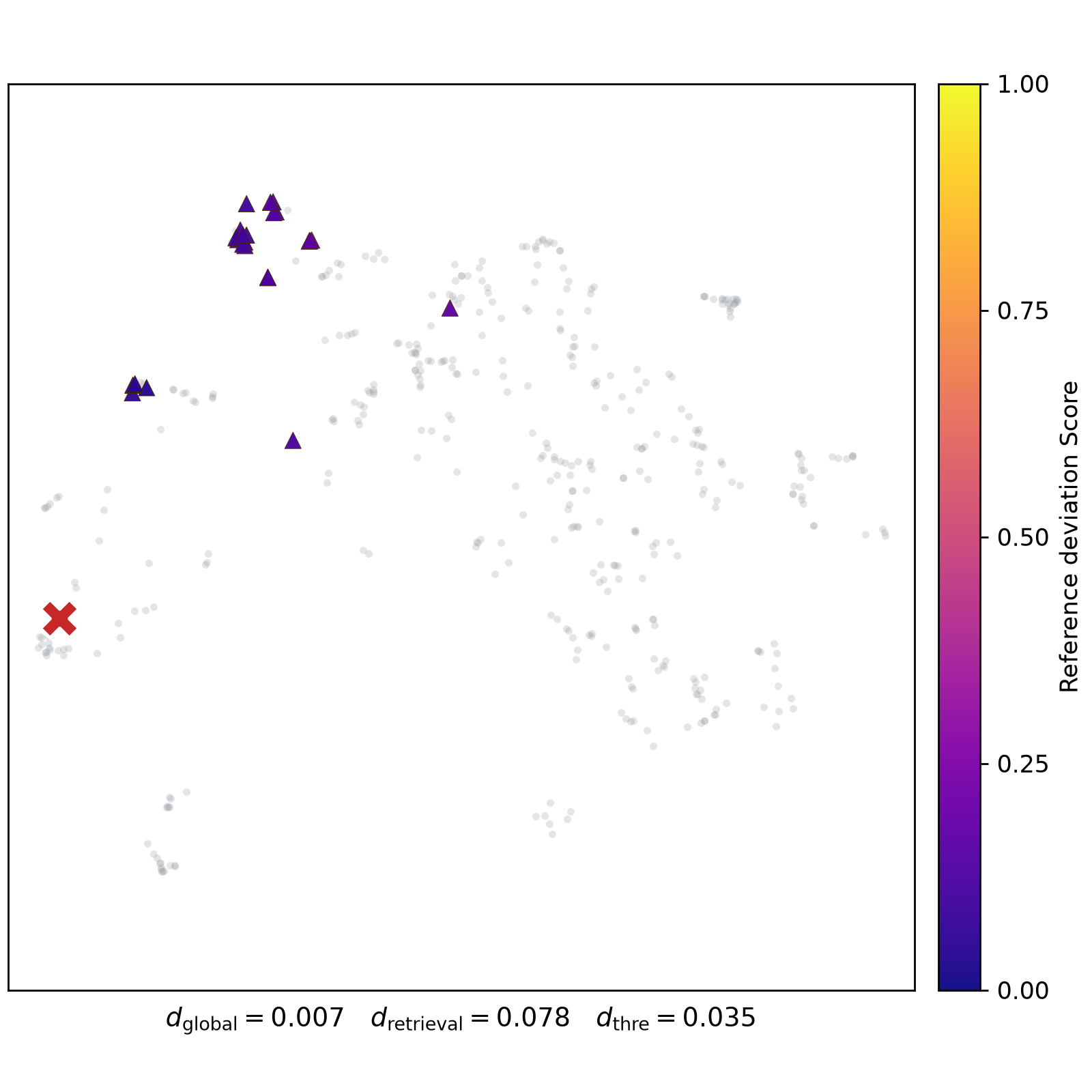}
&
\casepanel{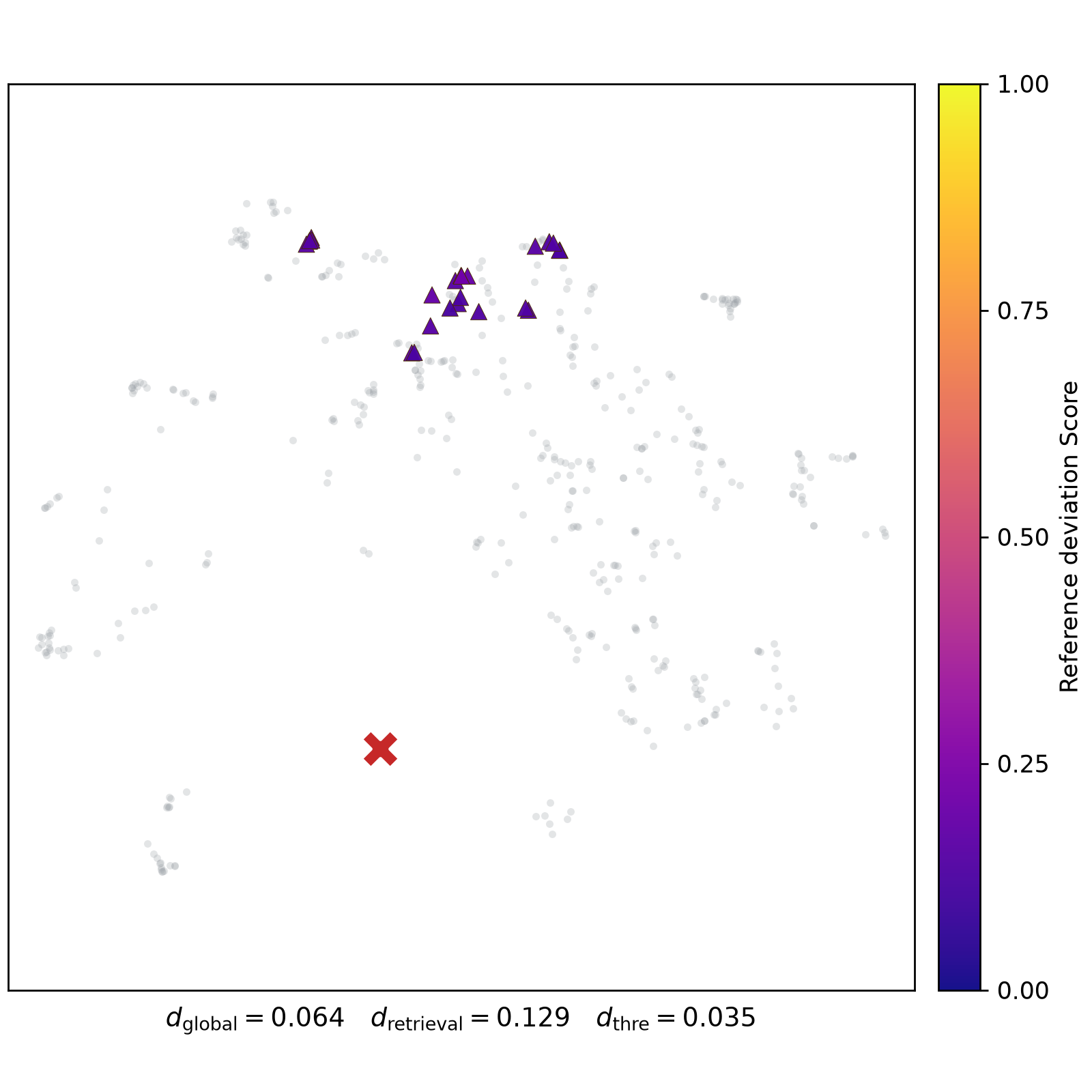}
&
\casepanel{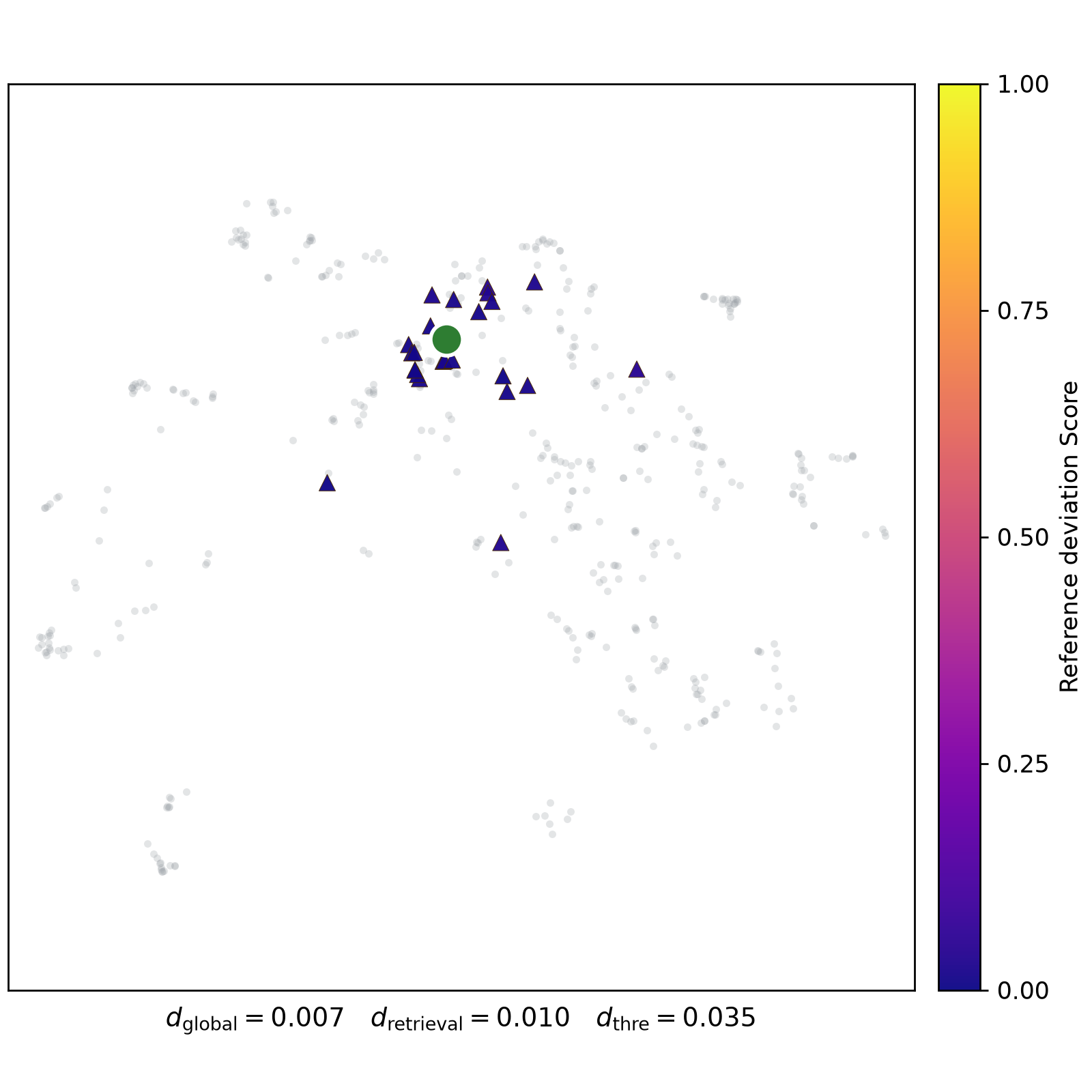}
\\[4mm]

\datasetname{SMAP}
&
\casepanel{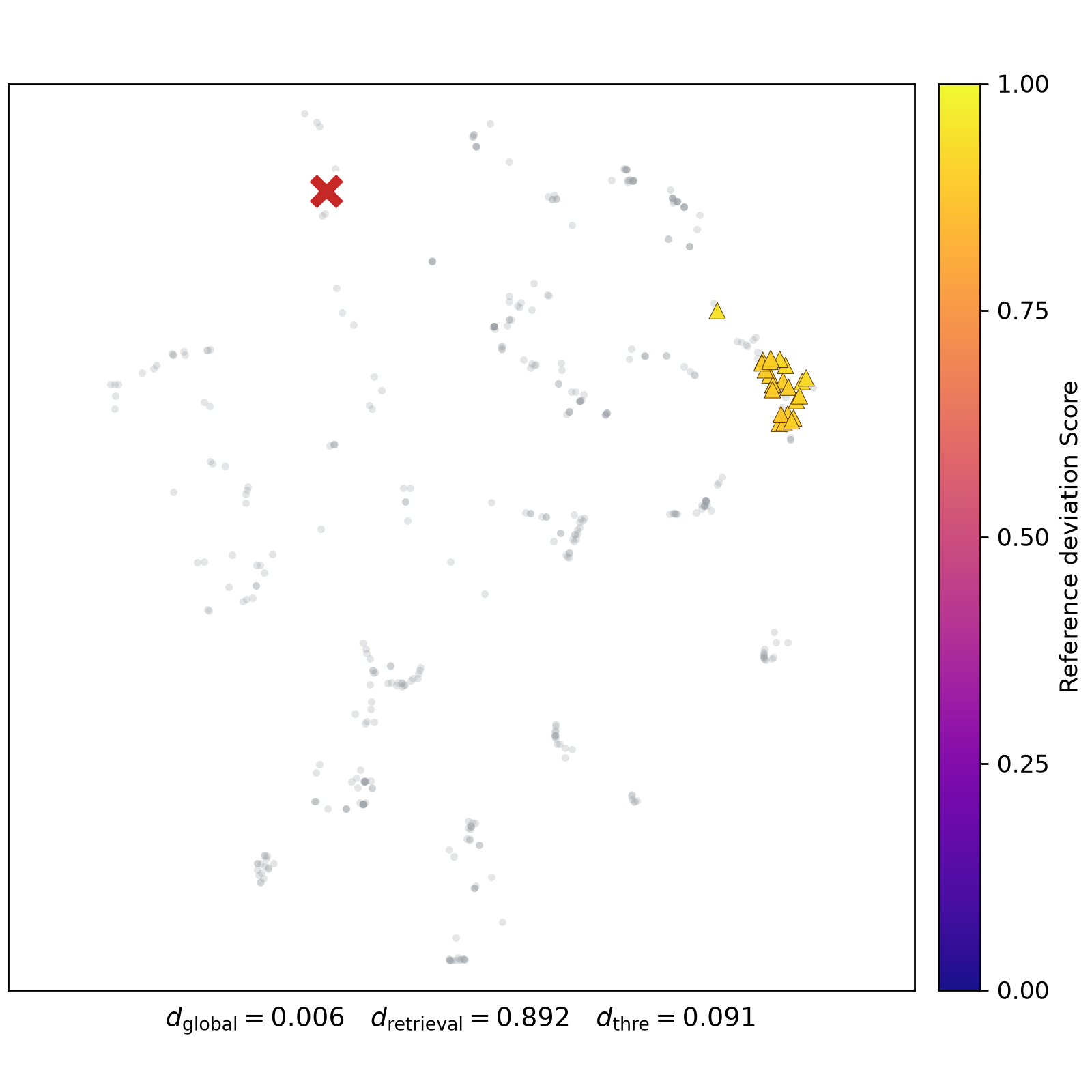}
&
\casepanel{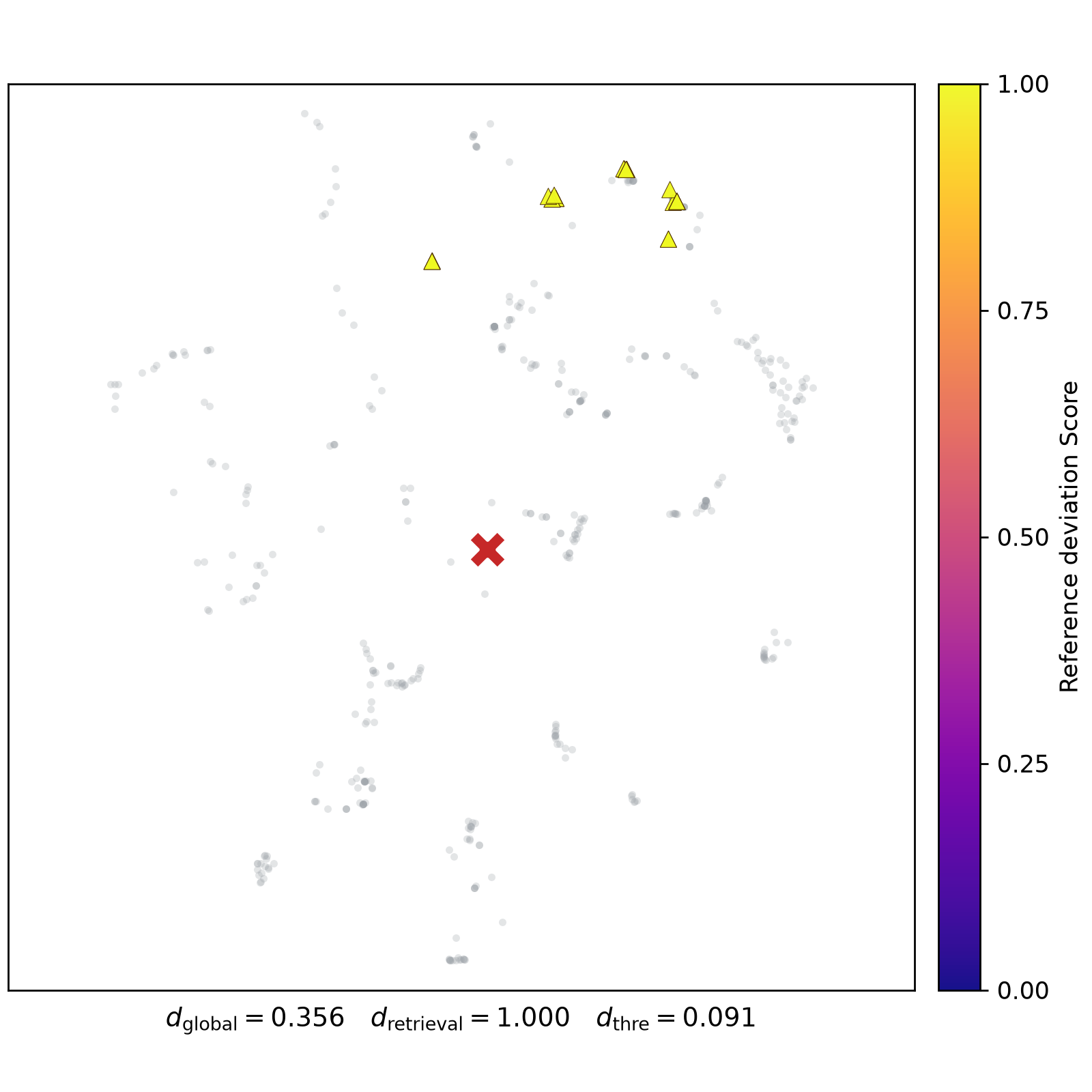}
&
\casepanel{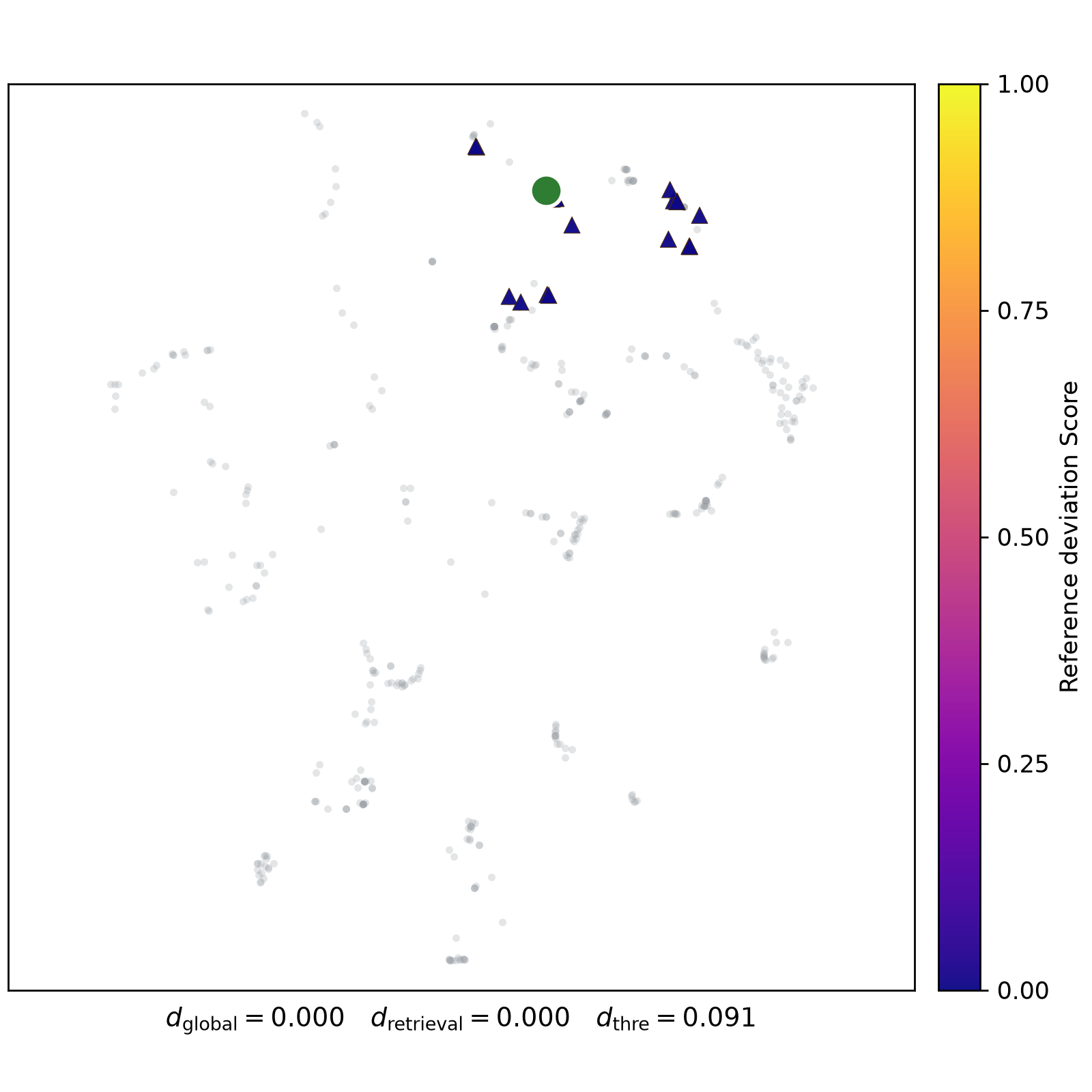}
\\
\end{tabular}

\caption{
Additional qualitative examples of context-compatible reference
retrieval on MSL and SMAP. 
}

\label{fig:qualitative_retrieval_part2}
\end{figure*}

Fig.~\ref{fig:qualitative_retrieval_part1}
and Fig.~\ref{fig:qualitative_retrieval_part2} visualize the retrieval
behavior of CoRE for context-dependent anomalies, globally detectable
anomalies, and normal samples across all five datasets. Gray dots
represent the global normal response memory, while colored triangles
denote the references retrieved according to the preceding context.
Green circles and red crosses indicate normal and anomalous test
responses, respectively. We use $d_g$ and $d_r$ to denote the
deviations from the global memory and the retrieved compatible
references, and $d_{\mathrm{thre}}$ denotes the corresponding
detection threshold.

For context-dependent anomalies, the test responses remain close to
some globally normal references, yielding
$d_g<d_{\mathrm{thre}}$. Global matching may therefore incorrectly
accept them as normal because it ignores whether these nearby
references are compatible with the preceding context. In contrast,
the references retrieved by CoRE concentrate in context-compatible
regions that are clearly separated from the test responses, resulting
in $d_r>d_{\mathrm{thre}}$ and making these anomalies distinguishable.
For globally detectable anomalies, both $d_g$ and $d_r$ exceed the
threshold because their responses intrinsically deviate from normal
patterns, showing that context-compatible retrieval preserves
sensitivity to response-level anomalies. For normal samples, the
responses remain close to their retrieved references and both
deviations stay below the threshold, indicating that CoRE can restrict
the reference scope without disrupting valid normal matches. The
consistent patterns across all five datasets qualitatively demonstrate
that context-compatible retrieval mitigates misleading cross-context
matches while retaining reliable detection of both normal samples and
globally detectable anomalies.

\begin{table}[t]
\centering
\small
\renewcommand{\arraystretch}{1.08}
\begin{tabular*}{\columnwidth}{
@{\extracolsep{\fill}}
lccc
@{}
}
\toprule
Method
& Params (M)
& Train (min)
& Test (s) \\
\midrule
CoRE
& 0.60
& 5.82
& 12.12 \\

PaAno
& 0.42
& \textbf{2.34}
& \underline{9.43} \\

GBOC
& \underline{0.21}
& \underline{3.12}
& \textbf{8.70} \\

IGAD
& \textbf{0.13}
& 5.07
& 11.31 \\

CAROTS
& 2.25
& 53.69
& 57.30 \\

CrossAD
& 5.28
& 61.67
& 48.50 \\
\bottomrule
\end{tabular*}

\caption{
Computational efficiency on SWaT measured using a single NVIDIA
RTX 5070 Ti GPU. Lower values indicate better efficiency. The best
and second-best results are highlighted in bold and underline,
respectively.
}
\label{tab:computational_efficiency}
\end{table}
\subsection{Computational Efficiency}
\label{app:computational_efficiency}

Table~\ref{tab:computational_efficiency} compares the computational
costs of CoRE and representative baselines on SWaT. CoRE contains
only $0.60$M parameters, substantially fewer than CAROTS and CrossAD,
and completes training and inference in $5.82$ minutes and $12.12$
seconds, respectively. Compared with the lightweight PaAno, GBOC,
and IGAD, CoRE introduces moderate additional costs due to its
sequential compatibility learning and context-compatible reference
retrieval. Nevertheless, its inference time remains close to these
methods and is considerably lower than that of CAROTS and CrossAD.
Considering the substantial detection improvements achieved by CoRE,
particularly on context-dependent anomalies, the additional
computation represents a favorable trade-off between detection
performance and efficiency.

\subsection{Stability across Random Seeds}
\label{app:seed_stability}




\begin{table*}[t]
\centering
\small
\setlength{\tabcolsep}{3pt}
\begin{tabular*}{\textwidth}{
@{\extracolsep{\fill}}llcccccc@{}
}
\toprule
Dataset & Metric & CoRE & CAROTS & PaAno & IGAD & GBOC & TSPulse-FT \\
\midrule
\multirow{3}{*}{SWaT}
& V-P
& $\mathbf{65.81\pm0.23}$
& $63.06\pm0.68$
& $29.56\pm0.48$
& $44.52\pm0.29$
& $50.06\pm1.12$
& $17.50\pm0.09$ \\
& V-R
& $\mathbf{86.28\pm0.43}$
& $79.32\pm0.47$
& $86.06\pm0.39$
& $64.11\pm0.31$
& $77.29\pm0.83$
& $48.10\pm0.11$ \\
& Aff-F1
& $\mathbf{85.63\pm0.71}$
& $74.31\pm0.35$
& $71.05\pm0.44$
& $72.95\pm0.22$
& $72.11\pm1.25$
& $69.14\pm0.13$ \\
\midrule
\multirow{3}{*}{PSM}
& V-P
& $\mathbf{71.96\pm0.17}$
& $67.99\pm0.21$
& $24.47\pm0.25$
& $60.39\pm0.28$
& $54.59\pm1.01$
& $16.62\pm0.06$ \\
& V-R
& $\mathbf{84.19\pm0.19}$
& $80.19\pm0.16$
& $69.64\pm0.34$
& $78.83\pm0.18$
& $76.77\pm1.26$
& $62.59\pm0.17$ \\
& Aff-F1
& $\mathbf{88.32\pm0.35}$
& $79.99\pm0.13$
& $71.72\pm0.20$
& $73.68\pm0.27$
& $72.49\pm0.95$
& $55.12\pm0.09$ \\
\midrule
\multirow{3}{*}{SMD}
& V-P
& $\mathbf{48.89\pm0.60}$
& $43.94\pm0.62$
& $13.28\pm0.59$
& $47.01\pm0.73$
& $36.61\pm1.05$
& $35.12\pm0.11$ \\
& V-R
& $\mathbf{90.42\pm0.24}$
& $87.37\pm0.55$
& $82.83\pm0.31$
& $88.12\pm0.13$
& $85.44\pm1.03$
& $80.46\pm0.12$ \\
& Aff-F1
& $\mathbf{90.07\pm0.46}$
& $79.16\pm0.34$
& $81.48\pm0.52$
& $81.20\pm0.35$
& $89.48\pm0.74$
& $73.68\pm0.14$ \\
\bottomrule
\end{tabular*}
\caption{Performance stability across five random seeds.
Results are reported as mean $\pm$ standard deviation (\%).
The best mean results are highlighted in bold.}
\label{tab:random_seed_stability}
\end{table*}

To evaluate the stability of CoRE and the reliability of
baseline comparisons, we report the mean and standard
deviation over five random seeds for CoRE and representative
baselines on SWaT, PSM, and SMD. Different seeds affect
parameter initialization, mini-batch sampling, and
stochastic optimization.

As shown in Table~\ref{tab:random_seed_stability},
CoRE maintains standard deviations below one percentage
point across all nine dataset--metric combinations, with
a maximum deviation of 0.71. Moreover, CoRE achieves
mean VUS-PR improvements of 2.75, 3.97, and 1.88
percentage points over the strongest evaluated baselines
on SWaT, PSM, and SMD, respectively.

For the closest comparisons, CoRE exhibits comparable
variability to PaAno in VUS-ROC on SWaT (0.43 vs.\ 0.39)
and lower variability than GBOC in Aff-F1 on SMD
(0.46 vs.\ 0.74). These results demonstrate that the
performance advantages of CoRE are consistently observed
across different random initializations rather than
being attributable to a particular run.

\end{document}